\documentclass[10pt,twocolumn,letterpaper]{article}

\usepackage[pagenumbers]{cvpr} 

\usepackage{tcolorbox}
\tcbuselibrary{breakable}
\usepackage{booktabs}
\usepackage[table]{xcolor}
\usepackage{pifont}
\usepackage{multirow}
\usepackage{booktabs}  
\usepackage{graphicx}  
\usepackage{pifont} 
\usepackage{fontawesome}

\definecolor{OurColor}{RGB}{224,242,255}

\definecolor{OurColor}{RGB}{203,227,213}
\definecolor{OurColor}{RGB}{220,207,244}
\definecolor{OurColor}{RGB}{220,207,244}
\definecolor{purp3}{RGB}{150,123,182}
\newcommand{\cmark}{\textcolor{ForestGreen}{\ding{51}}}
\newcommand{\xmark}{\textcolor{gray}{\ding{55}}}

\usepackage{cuted} 

\usepackage{currfile} 

\usepackage{caption} 

\usepackage{float}
\usepackage{cuted}
\usepackage{caption}

\usepackage{pgfplots}
\pgfplotsset{compat=1.17}

\newcommand{\tit}[1]{\smallskip\noindent\textbf{#1.}}
\newcommand{\tinytit}[1]{\noindent\textbf{#1.}}

\newcommand{\ours}{WikiVideoQA\xspace}

\def \ie {\emph{i.e.}}
\def \eg {\emph{e.g.}}

\newtcolorbox{promptbox}[2][purp3]{
    colback=#1!7!white,
    colframe=#1,
    coltitle=white,
    fonttitle=\bfseries\small,
    fontupper=\ttfamily\footnotesize,
    title=#2,
    boxrule=0.7pt,
    arc=2.5pt,
    left=6pt, right=6pt, top=5pt, bottom=5pt,
    breakable
}

\definecolor{lightgray}{gray}{0.92}

\newcommand\blfootnote[1]{%
  \begingroup
  \renewcommand\thefootnote{}\footnote{#1}%
  \addtocounter{footnote}{-1}%
  \endgroup
}

\definecolor{cvprblue}{rgb}{0.21,0.49,0.74}
\usepackage[pagebackref,breaklinks,colorlinks,allcolors=cvprblue]{hyperref}

\def\confName{CVPR}
\def\confYear{2027}

\title{\raisebox{-0.07cm}{\includegraphics[width=0.85cm]{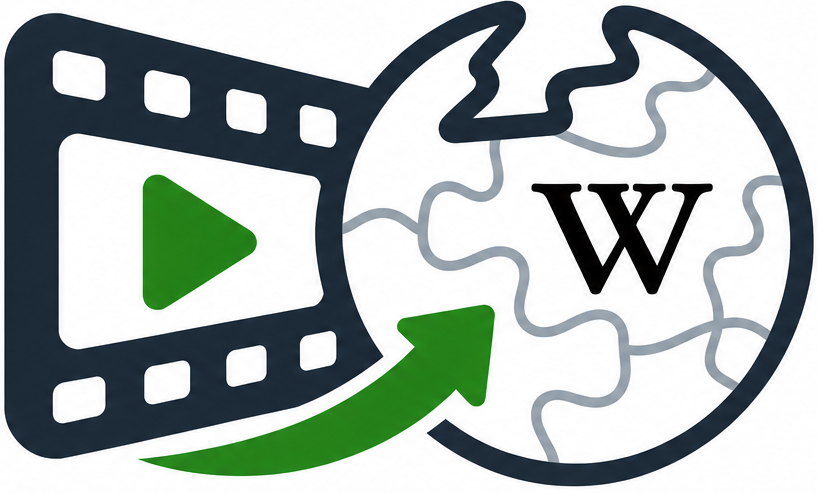}} WikiVideoQA: Linking Videos to Encyclopedic Knowledge}

\author{Marco Morini$^{*1}$ \quad Tobia Poppi$^{*1,2}$ \quad Sara Sarto$^1$ \quad Florian Schiffers$^3$  \\ Rita  Cucchiara$^{1}$ \quad Marcella Cornia$^1$ \quad Lorenzo Baraldi$^1$  \\
$^1$University of Modena and Reggio Emilia \quad $^2$University of Pisa \quad $^3$Amazon Prime Video\\
{\tt\small $^1$\{name.surname\}@unimore.it \quad $^2$\{name.surname\}@phd.unipi.it \quad $^3$floschi@amazon.com
}
\\
{\tt\small \href{https://aimagelab.github.io/WikiVideoQA/}{aimagelab.github.io/WikiVideoQA/}}
}

\begin{document}
\twocolumn[{%
  \renewcommand\twocolumn[1][]{#1}%
  \maketitle
  \begin{center}
  \vspace{-7mm}
  \includegraphics[width=\linewidth, trim=0 0 0pt 0, clip]{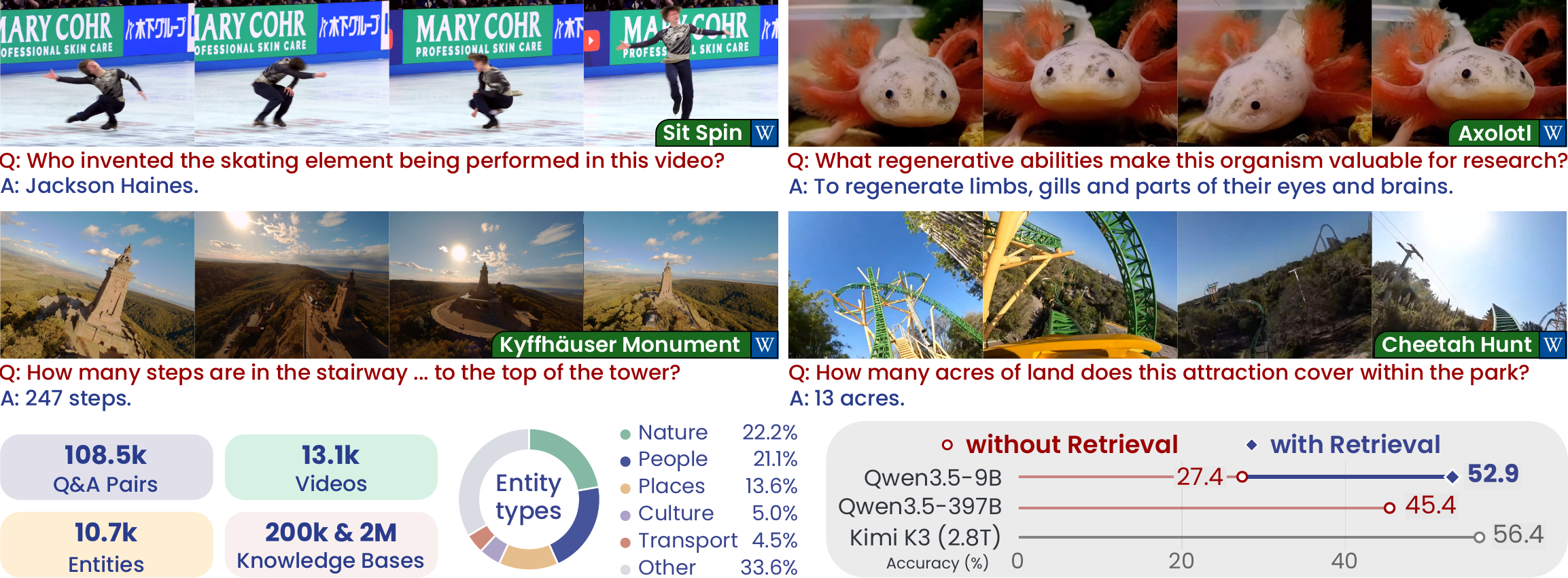}
  \end{center}
  \vspace{-13pt}
  \captionof{figure}{
  Overview of the \ours dataset. \textit{Top:} videos depicting fine-grained entities, paired with questions requiring encyclopedic knowledge that cannot be inferred from the videos alone. \textit{Bottom:} dataset statistics, entity types, and accuracy with and without retrieval.
  }
    \label{fig:teaser}
   \vspace{1.5em}
}] 
\begin{abstract}
\blfootnote{$^*$Equal contribution.}
Many questions about real-world videos cannot be answered from their visual content alone, as they require identifying the specific entity on screen and recalling long-tail knowledge that video language models often lack. For images, this problem is typically addressed by retrieving external documents, assuming that the entity is clearly visible in a single, curated image. In videos, however, the same entity may appear only briefly, under occlusion, or across shifting viewpoints, making the localization of visual evidence about the entity an integral part of the problem. To foster research in this direction, we introduce \textbf{\ours}, the first large-scale dataset for knowledge-based video question answering paired with controlled Wikipedia corpora. It contains 108.5k question--answer pairs over 15.5k video--entity pairs, filtered by a human-aligned multimodal judge and grounded in reference Wikipedia pages and supporting passages, together with two nested knowledge bases of 200k and 2M pages. Benchmarking several video language models, we show that retrieval is a more effective lever than scale, and that it enables a 9B model to surpass open models up to 40$\times$ larger. Still, current retrievers leave a large margin with respect to an oracle provided with the reference page, and their effectiveness on visually dynamic videos strongly depends on the selected input frames. 
\end{abstract}
    
\section{Introduction}
\label{sec:intro}

Video Language Models (VLMs) have made rapid progress in understanding video content and answering questions about it~\cite{bai2025qwen25vltechnicalreport,qwen3vl,zhang2024llava,wang2025internvl3,li2024llava, zhang2023video}, yet their evaluation has largely focused on what can be observed in the video itself, such as actions, objects, events, and their temporal relations~\cite{xiao2021next,li2024mvbench,fu2025video,zhou2025mlvu}. Many questions that people ask about the videos they watch online or record with phones and wearable cameras, however, go beyond what is shown on screen. A video may show a monument from different viewpoints without revealing how many steps lead to its platform, or a skater performing a spin without telling who first invented it (Fig.~\ref{fig:teaser}). Answering such questions requires recognizing the fine-grained entity depicted in the video and recalling detailed information about it. Such information typically lies in the long tail of encyclopedic knowledge, which is sparsely represented in pre-training data~\cite{evqa,infoseek}, leaving models prone to plausible but incorrect answers even when they correctly interpret the visual content~\cite{cao2026video}.

A natural solution is to condition the answer on documents retrieved from an external knowledge base~\cite{lewis2020retrieval}.
In the image domain, this paradigm has been extensively studied for knowledge-based visual question answering~\cite{marino2019ok,schwenk2022okvqa}. In particular, Encyclopedic-VQA~\cite{evqa} and InfoSeek~\cite{infoseek} established Wikipedia-scale settings that require identifying fine-grained entities and answering questions about their detailed properties, fostering a rich line of retrieval-augmented approaches~\cite{caffagni2024wiki,echosight,cocchi2025augmenting,hong2025knowledge,zhang2024mr,reag,yang2025omgm}. These benchmarks, however, share an implicit assumption: the visual evidence is a single, preselected image in which the entity is clearly visible, so that identifying the relevant visual evidence is never part of the task.

Videos break this assumption. Since they are recorded in unconstrained conditions, the entity of interest may appear only briefly, be partially occluded, or be observed from changing viewpoints as the camera moves or, in edited videos, across scene cuts. Some entities, such as athletic techniques or performed actions, are also defined by motion and can hardly be recognized from a single frame. Answering a knowledge-intensive question thus requires the model itself to locate the observations that best characterize the entity, and to use them to query the knowledge base. Although frame selection has been extensively studied for long-video understanding~\cite{aks,videotree}, its role in retrieving external knowledge remains largely unexplored. Prior video benchmarks involving external knowledge are either restricted to a single domain~\cite{knowit} or limited to a few thousand videos~\cite{okcv,cao2026video}, and none provides a fixed knowledge base for retrieval. 

To fill this gap, we introduce \textbf{\ours}, a large-scale dataset for Knowledge-based Video Question Answering (KB-VideoQA). We collect Wikimedia Commons videos depicting Wikipedia entities and retain only those that clearly show their target entity, using a multimodal judge calibrated on human annotations. For each retained video, we generate questions from the Wikipedia article of the depicted entity whose answers cannot be inferred from the video alone, pairing each answer with its supporting passage. The resulting dataset comprises 108.5k question--answer (QA) pairs over 15.5k video--entity pairs, spanning 13.1k unique videos and 10.7k entities. We further identify a \textit{Hard} subset of the most visually dynamic videos, in terms of camera motion, scene cuts, and appearance variability, and release two nested knowledge bases of 200k and 2M Wikipedia pages to evaluate retrieval at different scales.

Experimentally, we benchmark several VLMs, from 7B to 2.8T parameters, with and without retrieval, using both off-the-shelf and fine-tuned retrievers under different frame selection strategies. Our analysis reveals that:
(\textit{i}) parametric knowledge scales poorly with model size, as a 44$\times$ increase in parameters within the same model family yields only limited gains;
(\textit{ii}) retrieval, further improved by fine-tuning on our training split, is a far more efficient alternative, allowing a 9B model to outperform open models with up to 40$\times$ more total parameters, yet it remains the main bottleneck, as accuracy approaches 98\% when the reference page is provided; and
(\textit{iii}) the choice of frames for the retriever plays an important role, particularly on the Hard subset, where adaptive keyframe selection strategies substantially outperform both single-frame and uniformly sampled queries.

\noindent \textbf{Contributions.} Our contributions are as follows:
\begin{itemize}[leftmargin=1.4em,noitemsep,topsep=2pt]
    \item We introduce \ours, the first dataset that requires locating entity evidence within videos and connecting it to encyclopedic knowledge, with 108.5k QA pairs, supporting evidence, two nested knowledge bases, and a training split that effectively supervises retrieval.
    \item We design a curation pipeline in which a multimodal judge, aligned with human annotations via prompt optimization, retains only visually grounded pairs.
    \item We extensively evaluate VLMs and retrieval-augmented pipelines, showing that retrieval outweighs model scale yet remains the main bottleneck, and that input frames strongly affect retrieval on Hard videos.
\end{itemize}

\section{Related Work}
\label{sec:related}

\tinytit{Video Understanding}
Recent video language models have rapidly improved their ability to perceive and reason over video content~\cite{lin2024video,zhang2023video,li2024llava,zhang2024llava,bai2025qwen25vltechnicalreport,qwen3vl,wang2025internvl3,clark2026molmo2}. Benchmarks for evaluating them have become increasingly challenging, from short-clip QA~\cite{xu2017video,xiao2021next} to temporal reasoning~\cite{li2024mvbench,tempcompass} and long-video understanding~\cite{fu2025video,zhou2025mlvu,wu2024longvideobench,wang2025lvbench}, yet their questions consistently concern what can be observed in the video.
To handle long videos efficiently, a parallel line of work has explored how to identify the most informative content, through question-aware frame selection~\cite{yu2023self,yu2025frame,liu2025bolt,aks,zhang2025q,wang2026focus}, hierarchical frame organization~\cite{videotree,park2026too,chen2026event}, or iterative search over the video~\cite{videoagent,ye2025re,lin2026videoseek}, where frame selection serves to locate the answer within the video. In contrast, \ours targets questions whose answers lie outside the video, where the selected frames shape which knowledge can be retrieved.

\tit{Knowledge-Based Image Question Answering}
For images, knowledge-based QA targets questions whose answers require external knowledge beyond what is visible in the image. Early benchmarks~\cite{marino2019ok,schwenk2022okvqa} focused on commonsense and world knowledge, while Encyclopedic-VQA~\cite{evqa} and InfoSeek~\cite{infoseek} introduced Wikipedia-scale settings that require recognizing fine-grained entities, a problem closely related to open-domain visual entity recognition~\cite{hu2023open}. Retrieval-augmented generation has since become the standard approach to these benchmarks~\cite{caffagni2024wiki,echosight,cocchi2025augmenting,hong2025knowledge,zhang2024mr,reag}, recently refined through entity-centric retrieval, evidence filtering, and agentic search~\cite{hu2026entrag,wang2026beyond,hong2026cc,ning2026wiki,wu2026promsa,zhang2026mmagent}, supported by increasingly powerful multimodal retrievers~\cite{radford2021learning,eva,wei2023uniir,preflmr,caffagni2025ret,caffagni2026ret2,qwenembed}. All these works, however, operate on a single image in which the entity is clearly visible, whereas in videos the entity must first be located among frames that depict it only partially or intermittently.

\begin{table}[t]
\caption{Comparison of knowledge-based QA datasets. KB indicates whether a fixed knowledge base is provided for retrieval.}
\label{tab:dataset_comparison}
\vspace{-0.2cm}
\centering
    \centering
    \footnotesize
    \setlength{\tabcolsep}{0.5em}
    \resizebox{\linewidth}{!}{
    \begin{tabular}{l cc ccc}
        \toprule
        & \multicolumn{2}{c}{\textbf{Setting}} & \multicolumn{3}{c}{\textbf{Scale}} \\
        \cmidrule(lr){2-3} \cmidrule(lr){4-6}
        \textbf{Dataset} & \textbf{Video} & \textbf{KB}
        & \textbf{\#Entities} & \textbf{\#QAs} & \textbf{\#Videos} \\
        \midrule
        OK-VQA~\cite{marino2019ok}  & \xmark & \xmark & -- & 14.0k  & --    \\
        InfoSeek~\cite{infoseek}             & \xmark & \cmark & 11.0k   & 1.3M  & --    \\
        Encyclopedic-VQA~\cite{evqa}                    & \xmark & \cmark & 16.7k & 221k  & --    \\
        \midrule
        KnowIT VQA~\cite{knowit}             & \cmark & \xmark & --    & 24.3k & 12.1k \\
        OKCV~\cite{okcv}                     & \cmark & \xmark & --    & 41.0k & 2.0k \\
        Video SimpleQA~\cite{cao2026video}   & \cmark & \xmark & --    & 1.5k  & 1.1k  \\
        \rowcolor{OurColor!50}
        \textbf{\ours (Ours)} & \cmark & \cmark & \textbf{10.7k} & \textbf{108.5k} & \textbf{13.1k} \\
        \bottomrule
    \end{tabular}
    }
\vspace{-0.3cm}
\end{table}

\tit{Knowledge-Based Video Question Answering}
In the video domain, knowledge-based QA remains relatively underexplored, and existing benchmarks only partially cover this setting (cf.~Table~\ref{tab:dataset_comparison}). KnowIT VQA~\cite{knowit} is restricted to questions about a single television series, while OKCV~\cite{okcv} studies conversational QA over a limited set of videos, where only part of the questions require outside knowledge.
More recently, Video SimpleQA~\cite{cao2026video} shows that recognizing the depicted subject is the main bottleneck for the factuality of video language models and that retrieval consistently helps, but provides no knowledge base to measure it. 
Other benchmarks probe expert or intuitive knowledge without retrieval~\cite{zhao2025mmvu,videokr,vknowu}, while video deep research~\cite{videodr,videogaia,gao2026videosearcher,zhang2026adavdr} relies on the open web, hindering reproducibility. Retrieval-augmented video models, in turn, retrieve other videos~\cite{jeong2025videorag,martin2025wikivideo} or text extracted from the video itself~\cite{luo2025videorag}, rather than knowledge about the depicted entities. Closest to our work, FastV-RAG~\cite{li2026fastv} retrieves external knowledge for fine-grained VideoQA, while explicitly noting the lack of established benchmarks for this task. In contrast, \ours offers entity-centric encyclopedic questions at a substantially larger scale than prior video benchmarks, together with supporting evidence and fixed knowledge bases for reproducible retrieval evaluation.

\section{\ours Dataset}

\subsection{Problem Setting}
\label{sec:preliminaries}

\begin{figure}[t]
    \centering
        \includegraphics[width=0.98\linewidth]{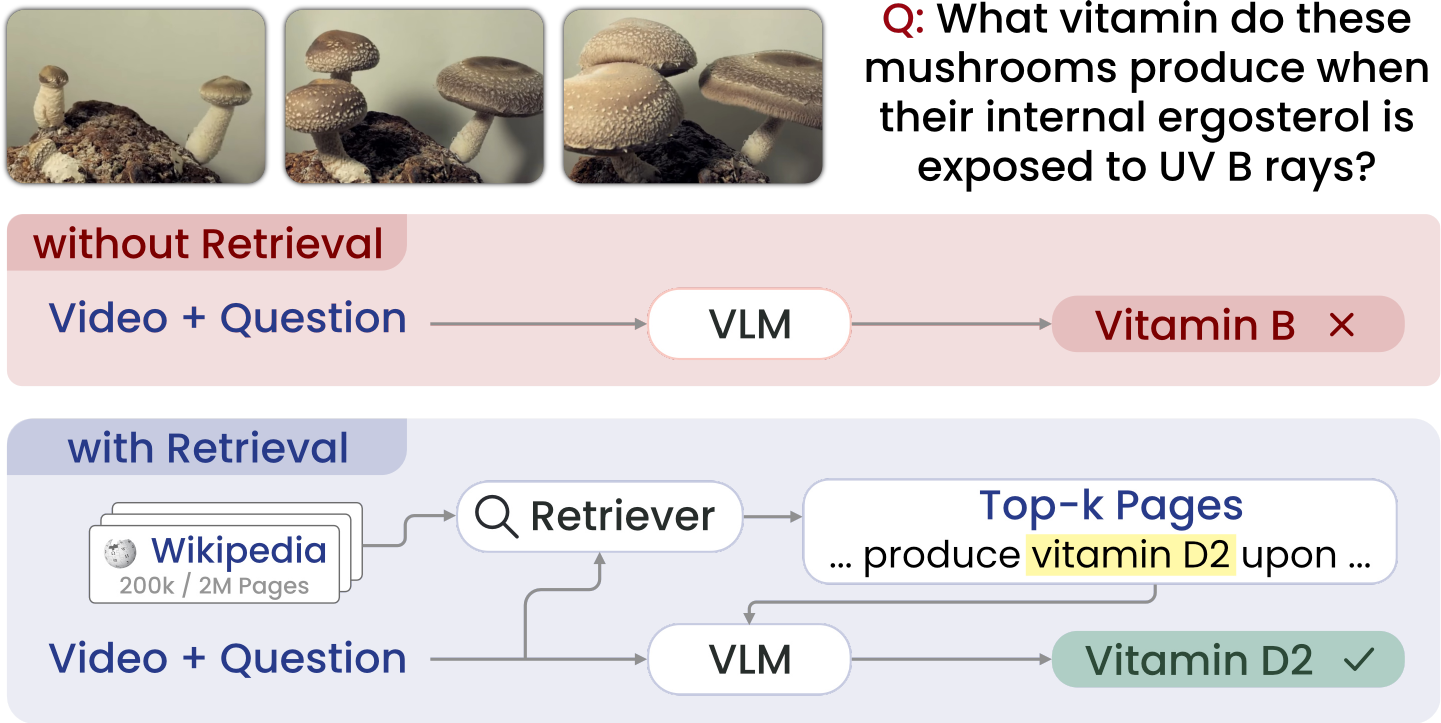}
        \vspace{-0.15cm}
        \caption{Overview of the KB-VideoQA task. Without retrieval, the model relies on its parametric knowledge and often answers incorrectly. With retrieval, the video queries a Wikipedia knowledge base, and the retrieved pages ground the answer.}
        \label{fig:task}
    \vspace{-0.4cm}
\end{figure}

\tinytit{Task Definition} Given a video $v$ and a question $q$ about an entity depicted in it, Knowledge-based Video Question Answering (KB-VideoQA) requires predicting an answer that depends on information beyond the visual content. This requires identifying the entity from the video and retrieving the external knowledge needed to answer (cf.~Fig.~\ref{fig:task}).

We consider an external knowledge base $\mathcal{K} = \{d_i\}_{i=1}^{N}$ of $N$ multimodal documents, where each document $d_i = (\mathcal{T}_i, I_i, \mathcal{P}_i)$ consists of its title and summary $\mathcal{T}_i$, an optional reference image $I_i$, and a set of passages $\mathcal{P}_i = \{p_{i,1}, \dots, p_{i,M_i}\}$. A retriever $\mathcal{R}$ selects the $k$ most relevant documents for the video--question pair, and a multimodal generator $\mathcal{G}$ produces the answer conditioned on the video, the question, and the retrieved documents:
\begin{equation}
  \mathcal{D}_k = \mathcal{R}(v, q; \mathcal{K}), \qquad a = \mathcal{G}(v, q, \mathcal{D}_k),
  \label{eq:task}
\end{equation}
with $\mathcal{D}_k \subseteq \mathcal{K}$ and $|\mathcal{D}_k| = k$.
In practice, the retrieval query is built from one or more frames sampled from $v$, optionally combined with $q$. The number and selection of these frames determine which visual evidence reaches the retriever, and can therefore substantially affect retrieval performance.

\begin{figure*}[t]
\vspace{-0.1cm}
    \centering
    \includegraphics[width=0.98\linewidth]{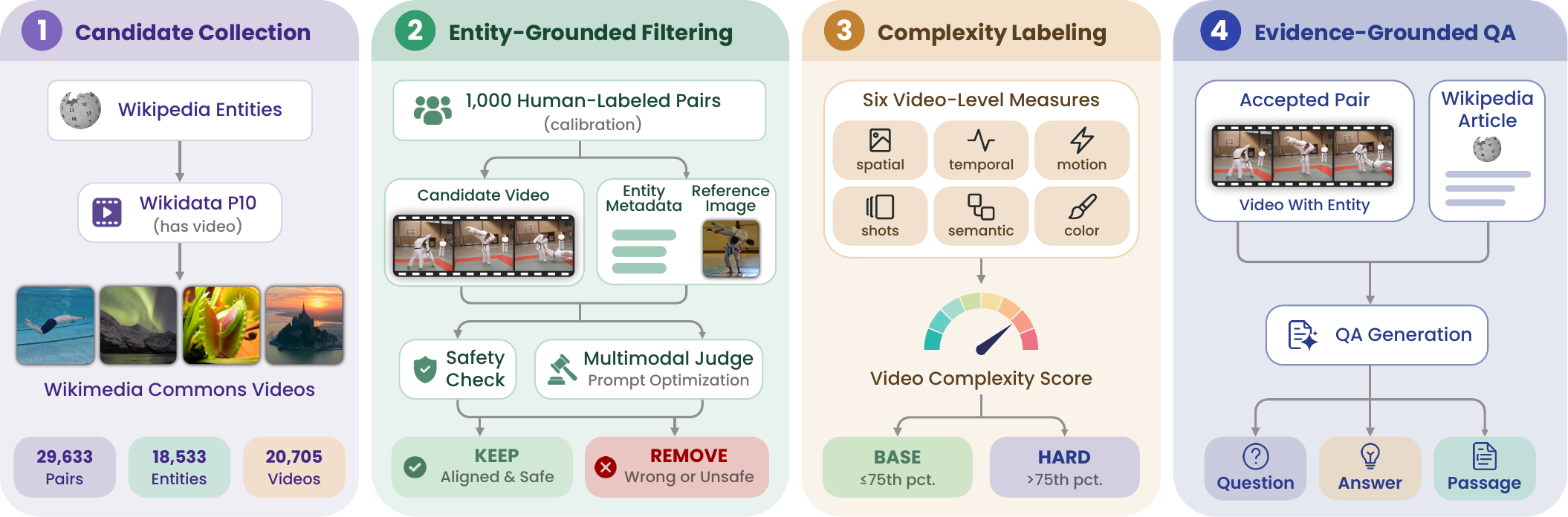}
    \vspace{-0.15cm}
    \caption{Overview of the \ours construction pipeline. Starting from Wikimedia Commons videos linked to Wikipedia entities, we retain only safe pairs in which the video clearly depicts its entity, label each video by visual complexity, and generate questions that require the Wikipedia article of the entity to be answered.}
    \label{fig:pipeline}
    \vspace{-0.4cm}
\end{figure*}

\tit{Design Principles}
\ours associates each video--question pair with a reference answer, a target entity, and supporting evidence from Wikipedia, following three principles.
\textbf{(\textit{i}) Visually grounded knowledge seeking.} Each question concerns a fine-grained entity depicted in the video but requires information that is not visually observable: the video serves to identify the entity, while the knowledge base supplies the answer.
\textbf{(\textit{ii}) Informative yet challenging video evidence.} Each video contains sufficient evidence to identify its entity, but this evidence may be partial, brief, or scattered across frames and viewpoints.
\textbf{(\textit{iii}) Verifiable external evidence.} Each answer is linked to a reference page and a supporting passage in the knowledge bases, making its factual basis inspectable and enabling separate evaluation of retrieval and generation.
Fig.~\ref{fig:pipeline} summarizes the dataset construction pipeline, in which entity-grounded filtering and complexity labeling enforce (\textit{ii}), while evidence-grounded QA generation enforces (\textit{i}) and (\textit{iii}).

\subsection{Candidate Collection}

We build on the entities of Encyclopedic-VQA~\cite{evqa} and InfoSeek~\cite{infoseek}, which cover a broad range of fine-grained categories and are already linked to Wikipedia, and complement them with additional entities from Wikidata~\cite{vrandecic2014wikidata}
that have an associated video on Wikimedia Commons. For each entity, we query Wikidata via SPARQL~\cite{sparql2013} for the videos associated through the \textit{video} property (Wikidata identifier P10) and hosted on Wikimedia Commons\footnote{\url{https://commons.wikimedia.org/}. We release only the video URLs, without redistributing the video files; each video remains subject to its original license, as specified on its Wikimedia Commons page.} (Step~1 in Fig.~\ref{fig:pipeline}). This yields 29,633 candidate video--entity pairs, covering 18,533 entities and 20,705 videos. Since an entity may appear in several videos and a video may depict several entities, we preserve these many-to-many associations.

\subsection{Entity-Grounded Video Filtering}
\label{sec:filtering}

Wikidata links are not curated for visual grounding: a video may be only thematically related to its entity, depict a different instance of the same category, or show the entity too briefly to be recognized. Since questions are later generated from the entity alone, any misaligned pair would yield questions that cannot be answered from the video. We therefore retain only pairs providing clear and unambiguous visual evidence of the entity (Step~2 in Fig.~\ref{fig:pipeline}). As manual verification does not scale and fine-grained identity judgments require external references, we encode this criterion in a small human-annotated set and use it to align a multimodal judge.

\tit{Human-Labeled Calibration Set}
We manually annotated 1,000 candidate pairs, inspecting each video together with the entity title, description, Wikidata type, and a reference image from Wikipedia or Wikidata. A pair was labeled \textit{keep} only if the video clearly depicts the target at the required level of specificity, and \textit{remove} otherwise, \eg, when it is only thematically related, shows a different entity, or contains several similar entities that cannot be disambiguated.

\tit{Reference-Assisted Multimodal Judge}
We apply these criteria at scale with a multimodal judge, Qwen3.5-122B-A10B~\cite{qwen35blog}, which receives the same information as the annotators and outputs a binary \textit{keep} or \textit{remove} decision. The reference image serves as an explicit visual anchor, which is particularly important for fine-grained, rare, or unfamiliar entities that the judge may not reliably recognize from its parametric knowledge alone.

\tit{Aligning the Judge via Multimodal Prompt Optimization}
A judge prompted with hand-written instructions does not always reproduce the human policy, as subtle criteria such as the required level of specificity are difficult to specify a priori. Rather than fine-tuning the judge, which would require far more annotations, we align it by optimizing its instructions. Since retaining a misaligned pair is far more harmful than discarding a valid one, we score candidate instructions $c$ as
\begin{equation}
  \mathcal{L}(c) = \alpha \, (1 - R_{\text{remove}}) + \beta \, (1 - R_{\text{keep}}), \quad \alpha > \beta,
  \label{eq:gepa_loss}
\end{equation}
where $R_{\text{remove}}$ and $R_{\text{keep}}$ are the fractions of human-labeled \textit{remove} and \textit{keep} pairs that the judge, prompted with $c$, correctly rejects and retains. We split the annotated pairs into training, validation, and test subsets, and keep a pool $\mathcal{C}$ of candidate instructions, initialized with the hand-written ones. At each iteration, a candidate is sampled from the Pareto front of $\mathcal{C}$, \ie, among those that are best on at least one validation pair, preserving complementary instructions. The judge is run with this candidate on a minibatch of training pairs, and a reflection model (Claude Opus 4.6~\cite{anthropic2026claudeopus46}) analyzes its errors, explains why they occurred (\eg, accepting a generic instance of the target category), and rewrites the instructions. The new candidate enters $\mathcal{C}$ only if it lowers $\mathcal{L}$ on the minibatch. Finally, the candidate with the lowest validation loss is frozen for large-scale filtering. Our procedure builds on GEPA~\cite{agrawal2026gepa}, which we extend to multimodal inputs and to the asymmetric objective in Eq.~\ref{eq:gepa_loss}.

\tit{Safety Filtering}
Independently of entity alignment, we exclude videos with unsuitable content, such as explicit sexual material, graphic violence, or harmful acts, even when they correctly depict their entity. We screen frames sampled from each video with LlavaGuard~\cite{helff2025llavaguard} and consider the video safe only if none of them is flagged. A pair is retained only if the judge outputs \textit{keep} and its video is safe.

\subsection{Video Complexity Labeling}
\label{sec:video_complexity}
Retained videos are not equally challenging: a resting animal can be recognized from a single frame, whereas a judo throw is defined by motion and can only be identified by observing how it unfolds. We therefore label each video as \textit{Base} or \textit{Hard} (Step~3 in Fig.~\ref{fig:pipeline}) through a normalized complexity score aggregating six measures: (\textit{i})~\textit{spatial detail}, from Sobel gradients; (\textit{ii})~\textit{temporal variation}, from intensity differences between frames; (\textit{iii})~\textit{motion complexity}, from Farneb\"ack optical flow~\cite{farneback2003two} after subtracting the median flow vector; (\textit{iv})~\textit{editing dynamics}, from shot frequency and duration variability; (\textit{v})~\textit{semantic diversity}, from distances between CLIP~\cite{radford2021learning} frame embeddings; and (\textit{vi})~\textit{color diversity}, from distances between HSV histograms. The most complex quarter of the videos forms the Hard subset. Because the score is model-agnostic, these subsets reflect intrinsic video difficulty rather than the weaknesses of any specific model. Details are provided in the supplementary.

\subsection{Evidence-Grounded QA Generation} 
\label{sec:qa_generation}

For each retained pair, we generate questions that require identifying the entity from the video and retrieving knowledge about it (Step~4 in Fig.~\ref{fig:pipeline}). Specifically, we prompt Claude Sonnet 4.5~\cite{anthropic2025claudesonnet45} with the Wikipedia article of the target entity to write entity-specific questions whose answers cannot be inferred from the video itself, each with a concise answer and a supporting passage from the article. Questions refer to the entity only through generic expressions (\eg, ``this bird'' or ``this structure''), so that it must be recognized from the visual input. The number of questions grows sublinearly with article length and is capped at 15, so that information-rich entities contribute more questions without dominating the dataset. The exact schedule, the complete generation prompt, and the decoding configuration are provided in the supplementary material.

\section{Dataset Overview and Quality Assessment}
\label{sec:quality}

\tinytit{Statistics} 
Overall, \ours contains 13,104 unique videos depicting 10,678 entities, forming 15,492 video--entity pairs and 108,541 question--answer pairs grounded in encyclopedic knowledge, with a median of six questions per pair. The collection preserves its many-to-many structure: 2,623 entities are associated with multiple videos, while 1,746 videos depict multiple entities. The videos span approximately 1,139 hours, with a median duration of 56.6 seconds and a mean of 312.9 seconds, reflecting a wide range of lengths. Entities cover diverse categories, including \textit{nature}, \textit{people}, \textit{places}, \textit{culture}, and \textit{transport}. Questions mainly ask for quantities and measurements (35\%), dates (15\%), and categorical attributes (15\%) of the entity. Each question is linked to its source video, target entity, reference Wikipedia page, and supporting passage; examples are provided in the supplementary material.

\tit{Splits} We split the dataset into training, validation, and test sets with an 80/10/10 ratio of QA pairs. All questions of the same video are assigned to the same split, so that no video is shared across splits. An entity may still occur in multiple splits when depicted in different videos; we therefore label each validation and test entity as \textit{seen} or \textit{unseen} in training, enabling future analyses of generalization to novel entities. The complete per-split statistics are shown in Table~\ref{tab:dataset_splits}.

\begin{table}[t]
\caption{Statistics of the dataset splits. Videos are disjoint across splits, while entities may be shared through different videos.}
\label{tab:dataset_splits}
\vspace{-0.2cm}
\centering
\footnotesize
\setlength{\tabcolsep}{0.30em}
\resizebox{0.95\linewidth}{!}{
\begin{tabular}{lccccc}
\toprule
\textbf{Split}
& \textbf{\# QAs (\%)}
& \textbf{\# Videos}
& \textbf{\# Entities}
& \textbf{Mean (s)}
& \textbf{Median (s)} \\
\midrule
Train & 86,779 (80.0) & 10,032 & 8,270 & 314.9 & 57.9 \\
Val & 10,886 (10.0) & 1,540 & 1,650 & 301.6 & 49.8 \\
Test & 10,876 (10.0) & 1,532 & 1,670 & 310.8 & 57.2 \\
\midrule
\rowcolor{OurColor!50}
All & 108,541 (100.0) & 13,104 & 10,678 & 312.9 & 56.6 \\
\bottomrule
\end{tabular}
}
\vspace{-0.5cm}
\end{table}

\begin{table*}[t]
\caption{
Retrieval results on \ours. We report R@$k$ (\%) on the full test set (All) and R@3 on its Base and Hard subsets, matching the top-3 documents used for answer generation, with the 200k and 2M knowledge bases. FT indicates whether the retriever is fine-tuned on the \ours training set. Best results are in bold, second-best are underlined.
}
\label{tab:retrieval_recalls}
\vspace{-0.2cm}
\centering
\footnotesize
\setlength{\tabcolsep}{0.45em}
\resizebox{\linewidth}{!}{
\begin{tabular}{l c ccccc cc ccccc cc}
\toprule
& & \multicolumn{7}{c}{\textbf{KB: 200k}} & \multicolumn{7}{c}{\textbf{KB: 2M}} \\
\cmidrule(lr){3-9} \cmidrule(lr){10-16}
& & \multicolumn{5}{c}{\textbf{All}} & \textbf{Base} & \textbf{Hard} & \multicolumn{5}{c}{\textbf{All}} & \textbf{Base} & \textbf{Hard} \\
\cmidrule(lr){3-7} \cmidrule(lr){8-8} \cmidrule(lr){9-9}
\cmidrule(lr){10-14} \cmidrule(lr){15-15} \cmidrule(lr){16-16}
\textbf{Retrieval Model} & \textbf{FT}
& R@1 & R@3 & R@5 & R@10 & R@20 & R@3 & R@3
& R@1 & R@3 & R@5 & R@10 & R@20 & R@3 & R@3 \\
\midrule
EVA-CLIP-8B~\cite{eva} & \xmark
& 14.1 & 23.2 & 27.6 & 35.0 & 41.3 & 24.4 & 20.0
& 6.0 & 11.3 & 14.1 & 18.2 & 23.5 & 12.1 & 9.4 \\
InternVideo2-6B~\cite{internvideo} & \xmark & 3.5 & 7.4 & 10.5 & 15.2 & 21.6 & 6.7 & 8.9 & 1.4 & 3.1 & 4.4 & 6.6 & 9.3 & 3.0 & 3.5 \\
\midrule
Qwen3-VL-Embedding-2B~\cite{qwenembed} & \xmark
& 16.1 & 27.1 & 32.7 & 40.0 & 46.8 & 25.9 & 30.0
& 9.4 & 17.5 & 22.1 & 27.5 & 35.3 & 17.5 & 17.6 \\
\rowcolor{OurColor!50}
Qwen3-VL-Embedding-2B~\cite{qwenembed} & \cmark
& 21.8 & 35.2 & 40.4 & 49.5 & \underline{58.0} & 35.3 & 34.8
& 14.2 & 23.8 & 28.6 & 35.0 & 41.8 & 23.9 & 23.5 \\
\midrule
Qwen3-VL-Embedding-8B~\cite{qwenembed} & \xmark
& \underline{25.3} & \underline{38.2} & \underline{44.5} & \underline{51.8} & 57.6 & \underline{36.5} & \underline{42.4}
& \underline{18.8} & \underline{28.9} & \underline{33.8} & \underline{39.8} & \underline{46.5} & \underline{27.6} & \underline{32.1} \\
\rowcolor{OurColor!50}
Qwen3-VL-Embedding-8B~\cite{qwenembed} & \cmark
& \textbf{28.5} & \textbf{42.7} & \textbf{48.8} & \textbf{56.9} & \textbf{64.4} & \textbf{42.0} & \textbf{44.7}
& \textbf{19.6} & \textbf{31.6} & \textbf{37.6} & \textbf{44.6} & \textbf{50.7} & \textbf{30.3} & \textbf{34.7} \\
\bottomrule
\end{tabular}
}
\vspace{-0.4cm}
\end{table*}

\tit{Knowledge Bases} To evaluate retrieval at different corpus scales, we release two Wikipedia knowledge bases containing approximately 200k and 2M pages. The 200k knowledge base starts from the 100k-page InfoSeek corpus~\cite{infoseek}, adds the reference pages of all target entities not already included, and is completed with Encyclopedic-VQA~\cite{evqa} pages selected by the CLIP~\cite{radford2021learning} similarity between their reference images and those of the target entities. This produces visually related distractors while ensuring that every target entity is represented in the corpus.
The 2M corpus combines the Encyclopedic-VQA knowledge base with all pages included in the 200k collection. We resolve duplicate entities and retain identical documents across the two collections. Consequently, the 200k knowledge base is a strict subset of the 2M knowledge base, and both collections contain the reference page of every target entity.

\tit{Entity-Alignment Calibration}
Of the 1,000 annotated pairs, we excluded 5 that did not pass the safety check, and used the remaining ones for prompt optimization (399), validation (199), and testing (397). Following Sec.~\ref{sec:filtering}, Claude Opus 4.6~\cite{anthropic2026claudeopus46} performed reflection on balanced batches of 20 training pairs, and we retained the instructions with the lowest validation loss. With $(\alpha, \beta) = (0.8, 0.2)$, optimization raised $R_{\text{remove}}$ from 76.1\% to 87.3\%, while $R_{\text{keep}}$ decreased only slightly, from 90.2\% to 89.0\%. 
Results with other loss weights are reported in the supplementary material.

\tit{Safety Filtering Validation}
The 1,000 calibration pairs were also manually annotated for content safety, yielding 5 unsafe and 995 safe videos. On this set, LlavaGuard~\cite{helff2025llavaguard} detected all unsafe videos while retaining 93.6\% of the safe ones, a conservative behavior that prioritizes excluding unsafe content at the cost of discarding few safe videos.

\tit{Generated QA Validation}
Two annotators independently evaluated 1,500 QA pairs from 300 video--entity pairs, sampled across complexity subsets and oversampling less frequent entity types. Each pair was judged on answer correctness, evidence support, and leakage of the entity or the answer, and a criterion was considered satisfied only when both annotators agreed. Under this protocol, 98.8\% of the answers are correct and 98.5\% are supported by the provided passage, while only 0.5\% of the questions disclose the target entity and none reveals the answer.

\section{Experiments}
\label{sec:exp}

\subsection{Experimental Setup and Details}
\label{sec:exp_setup}

\tinytit{Evaluation Protocol} We evaluate on the 10,876 QA pairs in the test split and report results on the full set (All) and on its Base and Hard subsets, which account for 71.5\% and 28.5\% of the test questions, respectively. Each question contributes once to the reported metrics, even when several questions refer to the same video.

\tit{Evaluation Metrics} For document retrieval, we report Recall@$k$ (R@$k$), \ie, the fraction of test samples whose reference Wikipedia page appears among the top-$k$ retrieved documents, matched through the entity-to-page mappings. For answer generation, we report accuracy as assessed by Qwen3.5-4B~\cite{qwen35blog}, used as a semantic judge: given the question, the reference answer, and the prediction, it determines whether the prediction is correct while accounting for equivalent formulations. On 1,488 human-annotated predictions, the judge agrees with human labels in 96.2\% of cases (Cohen's $\kappa = 0.92$). The judge prompt and validation protocol are in the supplementary material.

\tit{Knowledge Base Indexing}
We implement the retriever $\mathcal{R}$ with a multimodal embedding model that encodes every document of the knowledge base $\mathcal{K}$. Following prior KB-VQA approaches~\cite{cocchi2025augmenting,reag,echosight}, each document is represented by an embedding of its title and Wikipedia summary, \ie, the introductory section of the article. The embeddings are organized into a FAISS~\cite{douze2024faiss} index using HNSW graphs~\cite{malkov2018efficient} for efficient nearest-neighbor search. Indexing is performed once, offline, and is independent of the evaluation queries.

\tit{Retrieval and Answer Generation}
At inference time, the query is built from the video frames selected by the retrieval strategy under evaluation, combined with the question when the strategy requires it. The retriever returns the $k$ most similar documents, which are concatenated and provided to the generator $\mathcal{G}$ together with the video and the question. Unless otherwise specified, we retrieve $k = 3$ documents. All generators are evaluated without task-specific fine-tuning and receive 64 uniformly sampled frames together with the question; in the retrieval-augmented setting, they additionally receive the documents returned by the retriever module. The prompt template is given in the supplementary material.

\tit{Retriever Fine-Tuning}
To assess whether \ours provides useful supervision for video-to-document retrieval, we also fine-tune multimodal embedding models on its training split. We apply LoRA~\cite{hu2022lora} to the attention and MLP layers of each Transformer block and train for one epoch with a batch size of 128, using a multi-positive variant of the InfoNCE loss~\cite{oord2018representation} that accommodates videos associated with multiple entities.

\subsection{Retrieval Results}
\label{sec:retrieval_results}
Table~\ref{tab:retrieval_recalls} compares retrieval performance on the 200k and 2M knowledge bases. We consider three families of retrievers: EVA-CLIP-8B~\cite{eva}, an image encoder applied to the middle frame of each video; InternVideo2-6B~\cite{internvideo}, trained for video--text alignment; and Qwen3-VL-Embedding~\cite{qwenembed} at 2B and 8B parameters, which we evaluate both off-the-shelf and fine-tuned on \ours as described in Sec.~\ref{sec:exp_setup}.

InternVideo2 performs substantially worse than the other retrievers, suggesting that general video--text alignment does not translate into effective fine-grained entity retrieval. In contrast, Qwen3-VL-Embedding achieves the best results, and fine-tuning on \ours consistently improves it across model sizes and knowledge bases, raising R@3 on the 200k knowledge base from 27.1\% to 35.2\% for the 2B model and from 38.2\% to 42.7\% for the 8B model. This shows that \ours provides useful supervision for associating videos with encyclopedic entities.
Comparing Base and Hard videos reveals a further distinction: the single-frame EVA-CLIP degrades on the Hard subset, whereas the multi-frame Qwen3-VL-Embedding models achieve higher recall on it, indicating that aggregating multiple observations helps identify entities in visually dynamic videos.
Nevertheless, retrieval remains challenging as the knowledge base grows: with 2M pages, even the best model ranks the reference page among the top three results for only 31.6\% of the questions.

\subsection{VideoQA Results}
\label{sec:videoqa_results}

Table~\ref{tab:generation} reports the answer accuracy of representative video language models, ranging from 7B to 2.8T total parameters, with and without retrieval. Results for additional models are provided in the supplementary material.

\tit{Parametric Knowledge Scales Poorly}
Without retrieval, medium-scale models answer 17.5--27.5\% of the questions correctly. Larger models perform better, but at a steep cost in parameters: within the Qwen3.5 family~\cite{qwen35blog}, a 44$\times$ increase in size raises accuracy from 27.4\% to 45.4\%, while the best reference model, Kimi K3~\cite{team2026kimi}, reaches 56.4\% with 2.8T parameters. Most models also perform worse on Hard videos than on Base ones, by up to 4.8 points, as entities are harder to recognize in visually dynamic videos.

\tit{Retrieval Is More Efficient Than Scaling}
With the 200k knowledge base, retrieval improves all generators. Qwen3.5-9B reaches 52.9\%, surpassing Qwen3.5-397B-A17B without retrieval (45.4\%) despite having over 40$\times$ fewer parameters. Since all generators receive the same documents, the remaining differences reflect how well each model exploits the retrieved context. Retrieval also closes the gap between Base and Hard videos, which differ by at most 1.2 points, indicating that querying the knowledge base with multiple frames compensates for the difficulty of identifying the entity in visually dynamic videos.

\tit{Impact of Knowledge Base Scale}
With the 2M knowledge base, accuracy drops by 4.7 to 8.1 points, while retrieval still improves over the setting without retrieval by up to 21.1 points. As the generator is unchanged, this drop stems from retrieval, which becomes harder as the number of candidate pages grows, consistent with the lower recall in Sec.~\ref{sec:retrieval_results}.

\begin{table}[t]
\caption{
VideoQA results on \ours with the 200k and 2M knowledge bases. We report answer accuracy (\%) on the full test set (All) and on its Base and Hard subsets. Retrieval-augmented models receive the top-3 documents retrieved by the fine-tuned Qwen3-VL-Embedding-8B~\cite{qwenembed}. Proprietary and large-scale open models (shaded in gray) are reported for reference. Best results among 7--12B models are in bold.
}
\label{tab:generation}
\vspace{-0.2cm}

\centering
\footnotesize
\setlength{\tabcolsep}{0.18em}
\resizebox{\linewidth}{!}{
\begin{tabular}{l c ccc ccc}
\toprule
& & \multicolumn{3}{c}{\textbf{KB: 200k}} & \multicolumn{3}{c}{\textbf{KB: 2M}} \\
\cmidrule(lr){3-5} \cmidrule(lr){6-8}
\textbf{Model} & \textbf{Retrieval} & All & Base & Hard & All & Base & Hard \\
\midrule
\rowcolor{lightgray}
\multicolumn{8}{l}{\textit{Proprietary and large-scale models ($>$100B)}} \\
\rowcolor{lightgray!50}
GLM-4.6V-106B~\cite{hong2025glm}               & \xmark & 41.1 & 42.3 & 38.1 & 41.1 & 42.3 & 38.1 \\
\rowcolor{lightgray!50}
Qwen3.5-122B-A10B~\cite{qwen35blog}            & \xmark & 38.5 & 38.8 & 37.8 & 38.5 & 38.8 & 37.8 \\
\rowcolor{lightgray!50}
Qwen3-VL-235B-A22B~\cite{qwen3vl}              & \xmark & 38.1 & 39.5 & 34.7 & 38.1 & 39.5 & 34.7 \\
\rowcolor{lightgray!50}
InternVL3.5-241B-A28B~\cite{wang2025internvl3} & \xmark & 31.3 & 31.6 & 30.3 & 31.3 & 31.6 & 30.3 \\
\rowcolor{lightgray!50}
Qwen3.5-397B-A17B~\cite{qwen35blog}            & \xmark & 45.4 & 45.3 & 45.7 & 45.4 & 45.3 & 45.7 \\
\rowcolor{lightgray!50}
Kimi K3~\cite{team2026kimi}                    & \xmark & 56.4 & 55.9 & 57.7 & 56.4 & 55.9 & 57.7 \\
\rowcolor{lightgray!50}
Claude Sonnet 4.6~\cite{anthropic2026claudesonnet46} & \xmark & 51.1 & 51.9 & 49.0 & 51.1 & 51.9 & 49.0 \\
\rowcolor{lightgray!50}
Claude Opus 4.6~\cite{anthropic2026claudeopus46} & \xmark & 52.4 & 51.3 & 55.1 & 52.4 & 51.3 & 55.1 \\
\midrule
\rowcolor{lightgray}
\multicolumn{8}{l}{\textit{Medium-scale models (7--12B)}} \\
VideoLLaMA3-7B~\cite{zhang2025videollama3} & \xmark & 17.5 & 18.1 & 15.9 & 17.5 & 18.1 & 15.9 \\
Qwen2.5-VL-7B~\cite{bai2025qwen25vltechnicalreport} & \xmark & 22.1 & 22.7 & 20.7 & 22.1 & 22.7 & 20.7 \\
InternVL3.5-8B~\cite{wang2025internvl3}        & \xmark & 19.8 & 20.6 & 17.7 & 19.8 & 20.6 & 17.7 \\
Qwen3-VL-8B~\cite{qwen3vl}                     & \xmark & 26.5 & 27.3 & 24.4 & 26.5 & 27.3 & 24.4 \\
GLM-4.6V-9B Flash~\cite{hong2025glm}           & \xmark & 27.5 & 28.1 & 26.1 & 27.5 & 28.1 & 26.1 \\
Qwen3.5-9B~\cite{qwen35blog}                   & \xmark & 27.4 & 28.0 & 25.7 & 27.4 & 28.0 & 25.7 \\
Gemma 4-12B~\cite{team2026gemma}               & \xmark & 20.6 & 21.6 & 18.1 & 20.6 & 21.6 & 18.1 \\
\midrule
\rowcolor{lightgray}
\multicolumn{8}{l}{\textit{Retrieval-augmented medium-scale models (7--12B)}} \\
\rowcolor{OurColor!50}
VideoLLaMA3-7B~\cite{zhang2025videollama3} & \cmark & 25.9 & 25.9 & 26.0 & 21.2 & 21.1 & 21.7 \\
\rowcolor{OurColor!50}
Qwen2.5-VL-7B~\cite{bai2025qwen25vltechnicalreport} & \cmark & 43.9 & 44.1 & 43.3 & 36.5 & 36.6 & 36.5 \\
\rowcolor{OurColor!50}
InternVL3.5-8B~\cite{wang2025internvl3} & \cmark & 47.5 & 47.9 & 46.7 & 39.9 & 40.2 & 39.2 \\
\rowcolor{OurColor!50}
Qwen3-VL-8B~\cite{qwen3vl} & \cmark & 50.7 & 51.1 & 49.9 & 43.0 & 43.2 & 42.6 \\
\rowcolor{OurColor!50}
GLM-4.6V-9B Flash~\cite{hong2025glm} & \cmark & 50.4 & 50.3 & 50.7 & 42.4 & 42.3 & 42.7 \\
\rowcolor{OurColor!50}
Qwen3.5-9B~\cite{qwen35blog} & \cmark & \textbf{52.9} & \textbf{52.9} & \textbf{52.7} & \textbf{46.0} & \textbf{45.7} & \textbf{46.7} \\
\rowcolor{OurColor!50}
Gemma 4-12B~\cite{team2026gemma} & \cmark & 49.8 & 50.0 & 49.3 & 41.7 & 41.8 & 41.5 \\
\bottomrule
\end{tabular}
}
\vspace{-0.5cm}
\end{table}

\begin{table*}[t!]
\caption{
Comparison of retrieval strategies on \ours, using Qwen3.5-9B~\cite{qwen35blog} as the generator and Qwen3-VL-Embedding-8B~\cite{qwenembed} as the retriever. We report answer accuracy and R@3 on the full test set (All) and on its Base and Hard subsets. FT indicates whether the retriever is fine-tuned on \ours. Oracle results are shaded in gray, best non-oracle results are in bold.
}
\label{tab:retrieval_strategies}
\vspace{-0.2cm}
\centering
\footnotesize
\setlength{\tabcolsep}{0.5em}
\resizebox{\linewidth}{!}{
\begin{tabular}{lcc ccc ccc ccc ccc}
\toprule
& & &
\multicolumn{6}{c}{\textbf{KB: 200k}} &
\multicolumn{6}{c}{\textbf{KB: 2M}} \\
\cmidrule(lr){4-9}
\cmidrule(lr){10-15}

& & &
\multicolumn{3}{c}{\textbf{Accuracy}} &
\multicolumn{3}{c}{\textbf{R@3}} &
\multicolumn{3}{c}{\textbf{Accuracy}} &
\multicolumn{3}{c}{\textbf{R@3}} \\
\cmidrule(lr){4-6}
\cmidrule(lr){7-9}
\cmidrule(lr){10-12}
\cmidrule(lr){13-15}

\textbf{Retrieval Strategy}
& \textbf{\# Frames}
& \textbf{FT}
& All & Base & Hard
& All & Base & Hard
& All & Base & Hard
& All & Base & Hard \\
\midrule

No Retrieval
& -- & --
& 27.4 & 28.0 & 25.7
& -- & -- & --
& 27.4 & 28.0 & 25.7
& -- & -- & -- \\
\rowcolor{lightgray!50}
Oracle Page
& -- & --
& 97.9 & 97.9 & 97.7
& \textcolor{gray}{100.0} & \textcolor{gray}{100.0} & \textcolor{gray}{100.0}
& 97.9 & 97.9 & 97.7
& \textcolor{gray}{100.0} & \textcolor{gray}{100.0} & \textcolor{gray}{100.0} \\

\midrule

Question Only
& 0 & \xmark
& 34.5 & 35.3 & 32.4
& 17.4 & 17.8 & 16.7
& 30.8 & 31.6 & 28.9
& 8.1 & 8.3 & 7.7 \\

Uniform Frames
& 16 & \xmark
& 49.9 & 49.2 & 52.1
& 38.2 & 36.5 & 42.4
& 44.0 & 43.3 & 45.6
& 28.9 & 27.6 & 32.1 \\

Question + Uniform Frames
& 16 & \xmark
& 40.3 & 41.0 & 38.8
& 24.8 & 24.8 & 24.8
& 35.4 & 35.8 & 34.3
& 13.5 & 13.6 & 13.2 \\

\midrule

Middle Frame
& 1 & \xmark
& 44.7 & 47.1 & 38.5
& 30.3 & 32.7 & 24.2
& 39.7 & 42.0 & 34.0
& 22.6 & 25.0 & 16.8 \\

Question-Relevant Frame (SigLIP~\cite{siglip})
& 1 & \xmark
& 46.2 & 47.8 & 42.3
& 32.7 & 34.2 & 28.9
& 40.4 & 41.5 & 37.7
& 24.2 & 25.4 & 21.1 \\

\midrule

\rowcolor{OurColor!50}
Uniform Frames
& 16 & \cmark
& 52.9 & 52.9 & 52.7
& 42.7 & 42.0 & 44.7
& 46.0 & 45.7 & 46.7
& 31.6 & 30.3 & 34.7 \\

\rowcolor{OurColor!50}
Keyframe Selection (AKS~\cite{aks})
& 16 & \cmark
& \textbf{55.5} & \textbf{54.4} & \textbf{58.2}
& \textbf{45.2} & \textbf{43.2} & \textbf{50.1}
& \textbf{47.6} & \textbf{46.8} & \textbf{49.4}
& \textbf{33.0} & \textbf{31.1} & \textbf{37.6} \\

\bottomrule
\end{tabular}
}
\vspace{-0.4cm}
\end{table*}

\begin{figure*}[t]
    \centering
    \begin{subfigure}[t]{0.30\textwidth}
        \centering
        \includegraphics[width=\linewidth]{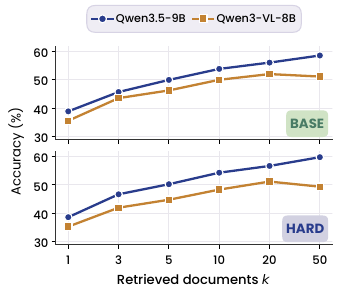}
        \caption{}
        \label{fig:retrieval-k}
    \end{subfigure}
    \hfill
    \begin{subfigure}[t]{0.30\textwidth}
        \centering
        \includegraphics[width=\linewidth]{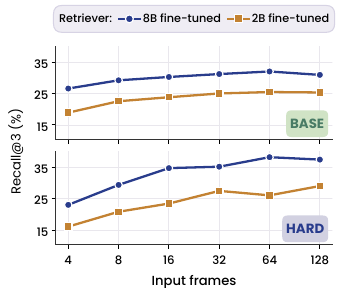}
        \caption{}
        \label{fig:retrieval-frames}
    \end{subfigure}
    \hfill
    \begin{subfigure}[t]{0.30\textwidth}
        \centering
        \includegraphics[width=\linewidth]{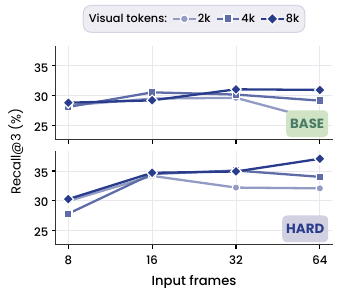}
        \caption{}
        \label{fig:visual-token-budget}
    \end{subfigure}
\vspace{-0.3cm}
    \caption{Ablation studies on the 2M knowledge base, reported for the Base and Hard subsets: (a) answer accuracy as a function of the number of retrieved documents $k$; (b) R@3 as a function of the number of input frames; (c) R@3 under fixed visual-token budgets.}
    \label{fig:retrieval-ablations}
\vspace{-0.5cm}
\end{figure*}

\subsection{Ablation Studies and Analyses}

\tinytit{Effect of Retrieval Strategy} 
Table~\ref{tab:retrieval_strategies} compares different retrieval strategies, using Qwen3.5-9B as the generator and Qwen3-VL-Embedding-8B as the retriever. Retrieving with the question alone achieves the lowest recall, showing that visual information is essential to identify the target entity. Using a single frame improves retrieval, especially when the frame is selected by question relevance with SigLIP~\cite{siglip}, although performance on Hard videos remains limited. Encoding 16 uniformly sampled frames further improves both recall and accuracy, with the largest gains on the Hard subset, indicating that multiple observations provide more reliable evidence for entity identification. In contrast, adding the question to the video query significantly reduces recall, possibly because questions focus on specific attributes rather than on the identity of the entity.

Fine-tuning the retriever on \ours improves performance across all metrics, confirming the value of the training data for learning video-to-document associations. The best results are obtained by further replacing uniform sampling with AKS~\cite{aks}, a method developed for long-video QA that selects frames by balancing their relevance to the question with temporal coverage of the video. This strategy is particularly effective on Hard videos, increasing R@3 from 34.7\% to 37.6\% with the 2M knowledge base. Nevertheless, the best configuration reaches 47.6\% accuracy, compared with 97.9\% when the reference page is provided, showing that retrieval remains the main bottleneck of the task. Further details of all considered strategies are provided in the supplementary material.

\tit{Number of Retrieved Documents}
Fig.~\ref{fig:retrieval-k} reports answer accuracy as a function of the number of retrieved documents $k$ for Qwen3.5-9B and Qwen3-VL-8B. Increasing $k$ improves accuracy for both generators, as the reference page is more likely to be included in the context. This gain, however, comes at the cost of substantially longer inputs, since $k=20$ and $k=50$ correspond to tens of Wikipedia pages processed alongside the video. Qwen3.5-9B continues to improve up to $k=50$, indicating that recent models can effectively locate relevant evidence within very long contexts. In contrast, Qwen3-VL-8B saturates around $k=20$ and slightly degrades beyond it, suggesting that additional documents eventually introduce more noise than useful evidence. In all other experiments, we use $k=3$ as a trade-off between accuracy and inference cost, also ensuring a fair comparison across generators.

\tit{Number of Input Frames}
Fig.~\ref{fig:retrieval-frames} reports R@3 as a function of the number of input frames for the fine-tuned Qwen3-VL-Embedding-2B and 8B retrievers. Increasing the number of frames improves recall for both models, with larger gains on Hard videos (\eg, $+$14.4 vs.\ $+$4.3 points on the Hard and Base subsets, respectively, for the 8B retriever when moving from 4 to 64 frames). 
The 8B retriever peaks at 64 frames on both subsets, while 2B achieves its best Hard recall at 128 frames.
These results are consistent with the target entity appearing only partially or intermittently in visually dynamic videos, where denser sampling increases the probability of capturing informative views of the entity.

\tit{Visual-Token Budget}
Fig.~\ref{fig:visual-token-budget} reports R@3 as a function of the number of input frames under fixed budgets of 2k, 4k, and 8k visual tokens, using the fine-tuned Qwen3-VL-Embedding-8B. Since the budget is shared across frames, sampling more frames reduces the spatial per-frame resolution, introducing a trade-off between temporal coverage and visual detail. On the Base subset, adding frames beyond 32 lowers recall with the smallest budget, while larger budgets remain stable. On the Hard subset, moving from 8 to 16 frames improves recall under all budgets, but further gains are observed only when enough tokens are available (\eg, 37.1\% vs.\ 32.1\% R@3 at 64 frames with 8k and 2k tokens). Overall, broader temporal coverage is most beneficial when sufficient spatial detail is preserved for each frame.

\section{Conclusion}
We introduced \ours, a large-scale dataset for KB-VideoQA that pairs videos of fine-grained entities with encyclopedic questions, supporting evidence, and two nested knowledge bases. Our experiments show that scaling model size alone yields limited gains, whereas retrieval enables much smaller models to outperform far larger ones. Retrieval nonetheless remains the main bottleneck, as providing the reference page yields near-perfect accuracy, and is strongly affected by the choice of input frames on visually dynamic videos. We hope \ours will foster research on video language models that effectively connect visual observations to encyclopedic knowledge.

\section*{Acknowledgments}
We acknowledge the CINECA award under the ISCRA initiative, for the availability of high-performance computing resources. This work has been supported by the EU Horizon project ``ELLIOT -  European Large Open Multi-Modal Foundation Models For Robust Generalization On Arbitrary Data Streams'' (No. 101214398) and by the EuroHPC JU project ``MINERVA'' (GA No. 101182737).

{
    \small
    \bibliographystyle{ieeenat_fullname}
    \bibliography{main}

@string{cvpr     = {CVPR}}

@string{cvprw    = {CVPR Workshops}}

@string{nips     = {NeurIPS}}

@string{iccv     = {ICCV}}

@string{eccv     = {ECCV}}

@string{iclr     = {ICLR}}

@string{acmmm    = {ACM Multimedia}}

@string{icml     = {ICML}}

@string{aaai     = {AAAI}}

@string{emnlp    = {EMNLP}}

@string{emnlpf   = {EMNLP Findings}}

@string{acl      = {ACL}}

@string{aclf     = {ACL Findings}}

@string{eacl      = {EACL}}

@string{ieeetpami  = {IEEE TPAMI}}

@string{tmm      = {IEEE TMM}}

@string{tmlr= {TMLR}}

@string{cacm= {Communications of the ACM}}

@inproceedings{evqa,
  title = {{Encyclopedic VQA: Visual Questions About Detailed Properties of Fine-Grained Categories}},
  author = {Mensink, Thomas and Uijlings, Jasper and Castrejon, Lluis and Goel, Arushi and Cadar, Felipe and Zhou, Howard and Sha, Fei and Araujo, Andr{\'e} and Ferrari, Vittorio},
  booktitle = iccv,
  year = {2023}
}

@article{okcv,
  title = {{Outside Knowledge Conversational Video (OKCV) Dataset -- Dialoguing over Videos}},
  author = {Reichman, Benjamin and Patsch, Constantin and Truxal, Jack and Jain, Atishay and Heck, Larry},
  journal = {arXiv preprint arXiv:2506.09953},
  year = {2025}
}

@inproceedings{aks,
  title = {{Adaptive Keyframe Sampling for Long Video Understanding}},
  author = {Tang, Xi and Qiu, Jihao and Xie, Lingxi and Tian, Yunjie and Jiao, Jianbin and Ye, Qixiang},
  booktitle = cvpr,
  year = {2025}
}

@article{qwen3vl,
  title = {{Qwen3-VL Technical Report}},
  author = {Bai, Shuai and Cai, Yuxuan and Chen, Ruizhe and Chen, Keqin and Chen, Xionghui and Cheng, Zesen and others},
  journal = {arXiv preprint arXiv:2511.21631},
  year = {2025}
}

@article{qwenembed,
  title = {{Qwen3-VL-Embedding and Qwen3-VL-Reranker: A Unified Framework for State-of-the-Art Multimodal Retrieval and Ranking}},
  author = {Li, Mingxin and Zhang, Yanzhao and Long, Dingkun and Chen, Keqin and Song, Sibo and Bai, Shuai and Yang, Zhibo and Xie, Pengjun and Yang, An and Liu, Dayiheng and others},
  journal = {arXiv preprint arXiv:2601.04720},
  year = {2026}
}

@article{eva,
  title = {{EVA-CLIP-18B: Scaling CLIP to 18 Billion Parameters}},
  author = {Sun, Quan and Wang, Jinsheng and Yu, Qiying and Cui, Yufeng and Zhang, Fan and Zhang, Xiaosong and Wang, Xinlong},
  journal = {arXiv preprint arXiv:2402.04252},
  year = {2024}
}

@inproceedings{internvideo,
  title = {{InternVideo2: Scaling Foundation Models for Multimodal Video Understanding}},
  author = {Wang, Yi and Li, Kunchang and Li, Xinhao and Yu, Jiashuo and He, Yinan and Wang, Chenting and others},
  booktitle = eccv,
  year = {2024}
}

@inproceedings{siglip,
  title = {{Sigmoid Loss for Language Image Pre-Training}},
  author = {Zhai, Xiaohua and Mustafa, Basil and Kolesnikov, Alexander and Beyer, Lucas},
  booktitle = iccv,
  year = {2023}
}

@inproceedings{reag,
  title = {{ReAG: Reasoning-Augmented Generation for Knowledge-based Visual Question Answering}},
  author = {Compagnoni, Alberto and Morini, Marco and Sarto, Sara and Cocchi, Federico and Caffagni, Davide and Cornia, Marcella and Baraldi, Lorenzo and Cucchiara, Rita},
  booktitle = cvpr,
  year = {2026}
}

@inproceedings{infoseek,
  title = {{Can Pre-trained Vision and Language Models Answer Visual Information-Seeking Questions?}},
  author = {Chen, Yang and Hu, Hexiang and Luan, Yi and Sun, Haitian and Changpinyo, Soravit and Ritter, Alan and Chang, Ming-Wei},
  booktitle = emnlp,
  year = {2023}
}

@inproceedings{knowit,
  title = {{KnowIT VQA: Answering Knowledge-Based Questions about Videos}},
  author = {Garcia, Noa and Otani, Mayu and Chu, Chenhui and Nakashima, Yuta},
  booktitle = aaai,
  year = {2020}
}

@inproceedings{yu2023self,
  title = {{Self-Chained Image-Language Model for Video Localization and Question Answering}},
  author = {Yu, Shoubin and Cho, Jaemin and Yadav, Prateek and Bansal, Mohit},
  booktitle = nips,
  year = {2023}
}

@inproceedings{yu2025frame,
  title = {{Frame-Voyager: Learning to Query Frames for Video Large Language Models}},
  author = {Yu, Sicheng and Jin, Chengkai and Wang, Huanyu and Chen, Zhenghao and Jin, Sheng and Zuo, Zhongrong and Xu, Xiaolei and Sun, Zhenbang and Zhang, Bingni and Wu, Jiawei and others},
  booktitle = iclr,
  year = {2025}
}

@inproceedings{liu2025bolt,
  title = {{BOLT: Boost Large Vision-Language Model Without Training for Long-form Video Understanding}},
  author = {Liu, Shuming and Zhao, Chen and Xu, Tianqi and Ghanem, Bernard},
  booktitle = cvpr,
  year = {2025}
}

@inproceedings{zhang2025q,
  title = {{Q-Frame: Query-aware Frame Selection and Multi-Resolution Adaptation for Video-LLMs}},
  author = {Zhang, Shaojie and Yang, Jiahui and Yin, Jianqin and Luo, Zhenbo and Luan, Jian},
  booktitle = iccv,
  year = {2025}
}

@inproceedings{park2026too,
  title = {{Too Many Frames, Not All Useful: Efficient Strategies for Long-Form Video QA}},
  author = {Park, Jongwoo and Ranasinghe, Kanchana and Kahatapitiya, Kumara and Ryu, Wonjeong and Kim, Donghyun and Ryoo, Michael S},
  booktitle = eacl,
  year = {2026}
}

@inproceedings{ye2025re,
  title = {{Re-thinking Temporal Search for Long-Form Video Understanding}},
  author = {Ye, Jinhui and Wang, Zihan and Sun, Haosen and Chandrasegaran, Keshigeyan and Durante, Zane and Eyzaguirre, Cristobal and Bisk, Yonatan and Niebles, Juan Carlos and Adeli, Ehsan and Fei-Fei, Li and others},
  booktitle = cvpr,
  year = {2025}
}

@inproceedings{preflmr,
  title = {{PreFLMR: Scaling Up Fine-Grained Late-Interaction Multi-modal Retrievers}},
  author = {Lin, Weizhe and Mei, Jingbiao and Chen, Jinghong and Byrne, Bill},
  booktitle = acl,
  year = {2024}
}

@inproceedings{echosight,
  title = {{EchoSight: Advancing Visual-Language Models with Wiki Knowledge}},
  author = {Yan, Yibin and Xie, Weidi},
  booktitle = emnlpf,
  year = {2024}
}

@inproceedings{tempcompass,
  title = {{TempCompass: Do Video LLMs Really Understand Videos?}},
  author = {Liu, Yuanxin and Li, Shicheng and Liu, Yi and Wang, Yuxiang and Ren, Shuhuai and Li, Lei and Chen, Sishuo and Sun, Xu and Hou, Lu},
  booktitle = aclf,
  year = {2024}
}

@inproceedings{videoagent,
  title = {{VideoAgent: Long-form Video Understanding with Large Language Model as Agent}},
  author = {Wang, Xiaohan and Zhang, Yuhui and Zohar, Orr and Yeung-Levy, Serena},
  booktitle = eccv,
  year = {2024}
}

@inproceedings{videotree,
  title = {{VideoTree: Adaptive Tree-based Video Representation for LLM Reasoning on Long Videos}},
  author = {Wang, Ziyang and Yu, Shoubin and Stengel-Eskin, Elias and Yoon, Jaehong and Cheng, Feng and Bertasius, Gedas and Bansal, Mohit},
  booktitle = cvpr,
  year = {2025}
}

@article{videodr,
  title = {{Watching, Reasoning, and Searching: A Video Deep Research Benchmark on Open Web for Agentic Video Reasoning}},
  author = {Liu, Chengwen and Yu, Xiaomin and Chang, Zhuoyue and Huang, Zhe and Zhang, Shuo and Lian, Heng and Dang, Jisheng and Xu, Rui and Hu, Sen and Hou, Jianheng and others},
  journal = {arXiv preprint arXiv:2601.06943},
  year = {2026}
}

@article{videogaia,
  title = {{VideoGAIA: A Benchmark for General AI Assistants on Agentic Video Understanding}},
  author = {Zhang, Fan and Yao, Guangming and Wu, Jinyang and Wu, Hao and Lian, Zheng and Geng, Xinyu and Chen, Jingdong and Yuan, Yi and Heng, Pheng-Ann},
  journal = {arXiv preprint arXiv:2608.14718},
  year = {2026}
}

@inproceedings{videokr,
  title = {{VideoKR: Towards Knowledge- and Reasoning-Intensive Video Understanding}},
  author = {Fu, Lin and Yang, Zheyuan and Wang, Yang and Song, Tingyu and Cohan, Arman and Zhao, Yilun},
  booktitle = icml,
  year = {2026}
}

@article{vknowu,
  title = {{VKnowU: Evaluating Visual Knowledge Understanding in Multimodal LLMs}},
  author = {Jiang, Tianxiang and Xia, Sheng and Xu, Yicheng and Wu, Linquan and Zeng, Xiangyu and Wang, Limin and Qiao, Yu and Wang, Yi},
  journal = {arXiv preprint arXiv:2511.20272},
  year = {2025}
}

@inproceedings{li2026fastv,
  title = {{FastV-RAG: Towards Fast and Fine-Grained Video QA with Retrieval-Augmented Generation}},
  author = {Li, Gen and Liu, Peiyu},
  booktitle = acl,
  year = {2026}
}

@inproceedings{cao2026video,
  title = {{Video SimpleQA: Towards Factuality Evaluation in Large Video Language Models}},
  author = {Cao, Meng and Hu, Pengfei and Wang, Yingyao and Gu, Jihao and Tang, Haoran and Zhao, Haoze and Wang, Chen and Dong, Jiahua and Yu, Wangbo and Zhang, Ge and others},
  booktitle = aaai,
  year = {2026}
}

@inproceedings{lin2024video,
  title = {{Video-LLaVA: Learning United Visual Representation by Alignment Before Projection}},
  author = {Lin, Bin and Ye, Yang and Zhu, Bin and Cui, Jiaxi and Ning, Munan and Jin, Peng and Yuan, Li},
  booktitle = emnlp,
  year = {2024}
}

@article{bai2025qwen25vltechnicalreport,
  title = {{Qwen2.5-VL Technical Report}},
  author = {Bai, Shuai and Chen, Keqin and Liu, Xuejing and Wang, Jialin and Ge, Wenbin and Song, Sibo and Dang, Kai and Wang, Peng and Wang, Shijie and Tang, Jun and others},
  journal = {arXiv preprint arXiv:2502.13923},
  year = {2025}
}

@article{wang2025internvl3,
  title = {{InternVL3.5: Advancing Open-Source Multimodal Models in Versatility, Reasoning, and Efficiency}},
  author = {Wang, Weiyun and Gao, Zhangwei and Gu, Lixin and Pu, Hengjun and Cui, Long and Wei, Xingguang and Liu, Zhaoyang and Jing, Linglin and Ye, Shenglong and Shao, Jie and others},
  journal = {arXiv preprint arXiv:2508.18265},
  year = {2025}
}

@article{hong2025glm,
  title = {{GLM-4.5V and GLM-4.1V-Thinking: Towards Versatile Multimodal Reasoning with Scalable Reinforcement Learning}},
  author = {Hong, Wenyi and Yu, Wenmeng and Gu, Xiaotao and Wang, Guo and Gan, Guobing and Tang, Haomiao and Cheng, Jiale and Qi, Ji and Ji, Junhui and Pan, Lihang and others},
  journal = {arXiv preprint arXiv:2507.01006},
  year = {2025}
}

@inproceedings{clark2026molmo2,
  title = {{Molmo2: Open Weights and Data for Vision-Language Models with Video Understanding and Grounding}},
  author = {Clark, Christopher and Zhang, Jieyu and Ma, Zixian and Park, Jae Sung and Tripathi, Rohun and Lee, Sangho and Salehi, Mohammadreza and Ren, Jason and Kim, Chris Dongjoo and Yang, Yinuo and others},
  booktitle = cvpr,
  year = {2026}
}

@inproceedings{agrawal2026gepa,
  title = {{GEPA: Reflective Prompt Evolution Can Outperform Reinforcement Learning}},
  author = {Agrawal, Lakshya A and Tan, Shangyin and Soylu, Dilara and Ziems, Noah and Khare, Rishi and Opsahl-Ong, Krista and Singhvi, Arnav and Shandilya, Herumb and Ryan, Michael J and Jiang, Meng and others},
  booktitle = iclr,
  year = {2026}
}

@misc{qwen35blog,
  title = {{Qwen3.5: Towards Native Multimodal Agents}},
  author = {{Qwen Team}},
  url = {https://qwen.ai/blog?id=qwen3.5},
  year = {2026}
}

@misc{anthropic2026claudeopus46,
  title = {{Introducing Claude Opus 4.6}},
  author = {{Anthropic}},
  url = {https://www.anthropic.com/news/claude-opus-4-6},
  year = {2026}
}

@misc{anthropic2026claudesonnet46,
  title = {{Introducing Claude Sonnet 4.6}},
  author = {{Anthropic}},
  url = {https://www.anthropic.com/news/claude-sonnet-4-6},
  year = {2026}
}

@misc{anthropic2025claudesonnet45,
  title = {{Introducing Claude Sonnet 4.5}},
  author = {{Anthropic}},
  url = {https://www.anthropic.com/news/claude-sonnet-4-5},
  year = {2025}
}

@article{team2026gemma,
  title = {{Gemma 4 Technical Report}},
  author = {{Gemma Team} and Abd, Sherif El and Aggarwal, Vaibhav and Algayres, Robin and Andreev, Alek and Bachem, Olivier and Ballantyne, Ian and Brick, Cormac and C{\u{a}}rbune, Victor and Casbon, Michelle and others},
  journal = {arXiv preprint arXiv:2607.02770},
  year = {2026}
}

@article{team2026kimi,
  title = {{Kimi K3: Open Frontier Intelligence}},
  author = {{Kimi Team} and Bai, Tongtong and Bai, Yifan and Bao, Yiping and Cai, Jianfeng and Cai, Xinyuan and Cao, Peizhou and Cao, Yuxuan and Chai, Ziwei and Charles, Y and others},
  journal = {arXiv preprint arXiv:2607.24653},
  year = {2026}
}

@inproceedings{helff2025llavaguard,
  title = {{LlavaGuard: An Open VLM-based Framework for Safeguarding Vision Datasets and Models}},
  author = {Helff, Lukas and Friedrich, Felix and Brack, Manuel and Schramowski, Patrick and Kersting, Kristian},
  booktitle = icml,
  year = {2025}
}

@inproceedings{farneback2003two,
  title = {{Two-Frame Motion Estimation Based on Polynomial Expansion}},
  author = {Farneb{\"a}ck, Gunnar},
  booktitle = {Scandinavian Conference on Image Analysis},
  year = {2003}
}

@inproceedings{radford2021learning,
  title = {{Learning Transferable Visual Models From Natural Language Supervision}},
  author = {Radford, Alec and Kim, Jong Wook and Hallacy, Chris and Ramesh, Aditya and Goh, Gabriel and Agarwal, Sandhini and Sastry, Girish and Askell, Amanda and Mishkin, Pamela and Clark, Jack and others},
  booktitle = icml,
  year = {2021}
}

@inproceedings{li2024mvbench,
  title = {{MVBench: A Comprehensive Multi-modal Video Understanding Benchmark}},
  author = {Li, Kunchang and Wang, Yali and He, Yinan and Li, Yizhuo and Wang, Yi and Liu, Yi and Wang, Zun and Xu, Jilan and Chen, Guo and Luo, Ping and others},
  booktitle = cvpr,
  year = {2024}
}

@article{zhang2024llava,
  title = {{LLaVA-Video: Video Instruction Tuning With Synthetic Data}},
  author = {Zhang, Yuanhan and Wu, Jinming and Li, Wei and Li, Bo and Ma, Zejun and Liu, Ziwei and Li, Chunyuan},
  journal = tmlr,
  year = {2025}
}

@inproceedings{zhang2023video,
  title = {{Video-LLaMA: An Instruction-tuned Audio-Visual Language Model for Video Understanding}},
  author = {Zhang, Hang and Li, Xin and Bing, Lidong},
  booktitle = emnlp,
  year = {2023}
}

@article{zhang2025videollama3,
  title = {{VideoLLaMA 3: Frontier Multimodal Foundation Models for Image and Video Understanding}},
  author = {Zhang, Boqiang and Li, Kehan and Cheng, Zesen and Hu, Zhiqiang and Yuan, Yuqian and Chen, Guanzheng and Leng, Sicong and Jiang, Yuming and Zhang, Hang and Li, Xin and others},
  journal = {arXiv preprint arXiv:2501.13106},
  year = {2025}
}

@inproceedings{marino2019ok,
  title = {{OK-VQA: A Visual Question Answering Benchmark Requiring External Knowledge}},
  author = {Marino, Kenneth and Rastegari, Mohammad and Farhadi, Ali and Mottaghi, Roozbeh},
  booktitle = cvpr,
  year = {2019}
}

@inproceedings{schwenk2022okvqa,
  title = {{A-OKVQA: A Benchmark for Visual Question Answering Using World Knowledge}},
  author = {Schwenk, Dustin and Khandelwal, Apoorv and Clark, Christopher and Marino, Kenneth and Mottaghi, Roozbeh},
  booktitle = eccv,
  year = {2022}
}

@inproceedings{xu2017video,
  title = {{Video Question Answering via Gradually Refined Attention over Appearance and Motion}},
  author = {Xu, Dejing and Zhao, Zhou and Xiao, Jun and Wu, Fei and Zhang, Hanwang and He, Xiangnan and Zhuang, Yueting},
  booktitle = acmmm,
  year = {2017}
}

@inproceedings{xiao2021next,
  title = {{NExT-QA: Next Phase of Question-Answering to Explaining Temporal Actions}},
  author = {Xiao, Junbin and Shang, Xindi and Yao, Angela and Chua, Tat-Seng},
  booktitle = cvpr,
  year = {2021}
}

@inproceedings{fu2025video,
  title = {{Video-MME: The First-Ever Comprehensive Evaluation Benchmark of Multi-modal LLMs in Video Analysis}},
  author = {Fu, Chaoyou and Dai, Yuhan and Luo, Yongdong and Li, Lei and Ren, Shuhuai and Zhang, Renrui and Wang, Zihan and Zhou, Chenyu and Shen, Yunhang and Zhang, Mengdan and others},
  booktitle = cvpr,
  year = {2025}
}

@inproceedings{zhou2025mlvu,
  title = {{MLVU: Benchmarking Multi-Task Long Video Understanding}},
  author = {Zhou, Junjie and Shu, Yan and Zhao, Bo and Wu, Boya and Liang, Zhengyang and Xiao, Shitao and Qin, Minghao and Yang, Xi and Xiong, Yongping and Zhang, Bo and others},
  booktitle = cvpr,
  year = {2025}
}

@inproceedings{wu2024longvideobench,
  title = {{LongVideoBench: A Benchmark for Long-context Interleaved Video-Language Understanding}},
  author = {Wu, Haoning and Li, Dongxu and Chen, Bei and Li, Junnan},
  booktitle = nips,
  year = {2024}
}

@inproceedings{wang2025lvbench,
  title = {{LVBench: An Extreme Long Video Understanding Benchmark}},
  author = {Wang, Weihan and He, Zehai and Hong, Wenyi and Cheng, Yean and Zhang, Xiaohan and Qi, Ji and Ding, Ming and Gu, Xiaotao and Huang, Shiyu and Xu, Bin and others},
  booktitle = iccv,
  year = {2025}
}

@article{li2024llava,
  title = {{LLaVA-OneVision: Easy Visual Task Transfer}},
  author = {Li, Bo and Zhang, Yuanhan and Guo, Dong and Zhang, Renrui and Li, Feng and Zhang, Hao and Zhang, Kaichen and Zhang, Peiyuan and Li, Yanwei and Liu, Ziwei and others},
  journal = tmlr,
  year = {2025}
}

@inproceedings{lewis2020retrieval,
  title = {{Retrieval-Augmented Generation for Knowledge-Intensive NLP Tasks}},
  author = {Lewis, Patrick and Perez, Ethan and Piktus, Aleksandra and Petroni, Fabio and Karpukhin, Vladimir and Goyal, Naman and K{\"u}ttler, Heinrich and Lewis, Mike and Yih, Wen-tau and Rockt{\"a}schel, Tim and others},
  booktitle = nips,
  year = {2020}
}

@inproceedings{caffagni2024wiki,
  title = {{Wiki-LLaVA: Hierarchical Retrieval-Augmented Generation for Multimodal LLMs}},
  author = {Caffagni, Davide and Cocchi, Federico and Moratelli, Nicholas and Sarto, Sara and Cornia, Marcella and Baraldi, Lorenzo and Cucchiara, Rita},
  booktitle = cvprw,
  year = {2024}
}

@inproceedings{cocchi2025augmenting,
  title = {{Augmenting Multimodal LLMs with Self-Reflective Tokens for Knowledge-based Visual Question Answering}},
  author = {Cocchi, Federico and Moratelli, Nicholas and Cornia, Marcella and Baraldi, Lorenzo and Cucchiara, Rita},
  booktitle = cvpr,
  year = {2025}
}

@inproceedings{hong2025knowledge,
  title = {{Knowledge-based Visual Question Answer with Multimodal Processing, Retrieval and Filtering}},
  author = {Hong, Yuyang and Gu, Jiaqi and Yang, Qi and Fan, Lubin and Wu, Yue and Wang, Ying and Ding, Kun and Xiang, Shiming and Ye, Jieping},
  booktitle = nips,
  year = {2025}
}

@article{zhang2024mr,
  title = {{mR$^2$AG: Multimodal Retrieval-Reflection-Augmented Generation for Knowledge-Based VQA}},
  author = {Zhang, Tao and Zhang, Ziqi and Ma, Zongyang and Chen, Yuxin and Qi, Zhongang and Yuan, Chunfeng and Li, Bing and Pu, Junfu and Zhao, Yuxuan and Xie, Zehua and others},
  journal = tmm,
  year = {2026}
}

@inproceedings{wei2023uniir,
  title = {{UniIR: Training and Benchmarking Universal Multimodal Information Retrievers}},
  author = {Wei, Cong and Chen, Yang and Chen, Haonan and Hu, Hexiang and Zhang, Ge and Fu, Jie and Ritter, Alan and Chen, Wenhu},
  booktitle = eccv,
  year = {2024}
}

@inproceedings{caffagni2025ret,
  title = {{Recurrence-Enhanced Vision-and-Language Transformers for Robust Multimodal Document Retrieval}},
  author = {Caffagni, Davide and Sarto, Sara and Cornia, Marcella and Baraldi, Lorenzo and Cucchiara, Rita},
  booktitle = cvpr,
  year = {2025}
}

@article{caffagni2026ret2,
  title = {{Recurrence Meets Transformers for Universal Multimodal Retrieval}},
  author = {Caffagni, Davide and Sarto, Sara and Cornia, Marcella and Baraldi, Lorenzo and Cucchiara, Rita},
  journal = ieeetpami,
  year = {2026}
}

@inproceedings{jeong2025videorag,
  title = {{VideoRAG: Retrieval-Augmented Generation over Video Corpus}},
  author = {Jeong, Soyeong and Kim, Kangsan and Baek, Jinheon and Hwang, Sung Ju},
  booktitle = aclf,
  year = {2025}
}

@inproceedings{luo2025videorag,
  title = {{Video-RAG: Visually-aligned Retrieval-Augmented Long Video Comprehension}},
  author = {Luo, Yongdong and Zheng, Xiawu and Li, Guilin and Yin, Shukang and Lin, Haojia and Fu, Chaoyou and Huang, Jinfa and Ji, Jiayi and Chao, Fei and Luo, Jiebo and others},
  booktitle = nips,
  year = {2025}
}

@inproceedings{hu2023open,
  title = {{Open-domain Visual Entity Recognition: Towards Recognizing Millions of Wikipedia Entities}},
  author = {Hu, Hexiang and Luan, Yi and Chen, Yang and Khandelwal, Urvashi and Joshi, Mandar and Lee, Kenton and Toutanova, Kristina and Chang, Ming-Wei},
  booktitle = iccv,
  year = {2023}
}

@article{douze2024faiss,
  title = {{The Faiss Library}},
  author = {Douze, Matthijs and Guzhva, Alexandr and Deng, Chengqi and Johnson, Jeff and Szilvasy, Gergely and Mazar{\'e}, Pierre-Emmanuel and Lomeli, Maria and Hosseini, Lucas and J{\'e}gou, Herv{\'e}},
  journal = {arXiv preprint arXiv:2401.08281},
  year = {2024}
}

@article{malkov2018efficient,
  title = {{Efficient and Robust Approximate Nearest Neighbor Search Using Hierarchical Navigable Small World Graphs}},
  author = {Malkov, Yu A and Yashunin, Dmitry A},
  journal = ieeetpami,
  volume = {42},
  pages = {824--836},
  year = {2020}
}

@inproceedings{hu2022lora,
  title = {{LoRA: Low-Rank Adaptation of Large Language Models}},
  author = {Hu, Edward J and Shen, Yelong and Wallis, Phillip and Allen-Zhu, Zeyuan and Li, Yuanzhi and Wang, Shean and Wang, Lu and Chen, Weizhu},
  booktitle = iclr,
  year = {2022}
}

@article{oord2018representation,
  title = {{Representation Learning with Contrastive Predictive Coding}},
  author = {van den Oord, Aaron and Li, Yazhe and Vinyals, Oriol},
  journal = {arXiv preprint arXiv:1807.03748},
  year = {2018}
}

@inproceedings{wang2026focus,
  title = {{Where to Focus: Query-Modulated Multimodal Keyframe Selection for Long Video Understanding}},
  author = {Wang, Shaoguang and Guo, Weiyu and Chen, Ziyang and Hu, Xuming and Xiong, Hui},
  booktitle = acmmm,
  year = {2026}
}

@article{chen2026event,
  title = {{Event-Anchored Frame Selection for Effective Long-Video Understanding}},
  author = {Chen, Wang and Luo, Yongdong and Zeng, Yuhui and Lin, Luojun and Xie, Tianyu and Chao, Fei and Ji, Rongrong and Zheng, Xiawu},
  journal = {arXiv preprint arXiv:2603.00983},
  year = {2026}
}

@inproceedings{lin2026videoseek,
  title = {{VideoSeek: Long-Horizon Video Agent with Tool-Guided Seeking}},
  author = {Lin, Jingyang and Wu, Jialian and Liu, Jiang and Sun, Ximeng and Wang, Ze and Yu, Xiaodong and Luo, Jiebo and Liu, Zicheng and Barsoum, Emad},
  booktitle = cvpr,
  year = {2026}
}

@article{vrandecic2014wikidata,
  title = {{Wikidata: A Free Collaborative Knowledgebase}},
  author = {Vrande{\v{c}}i{\'c}, Denny and Kr{\"o}tzsch, Markus},
  journal = cacm,
  volume = {57},
  pages = {78--85},
  year = {2014}
}

@misc{sparql2013,
  title = {{SPARQL 1.1 Query Language}},
  author = {Harris, Steve and Seaborne, Andy},
  url = {https://www.w3.org/TR/sparql11-query/},
  year = {2013}
}

@inproceedings{hu2026entrag,
  title = {{EntRAG: Entity-Centric Retrieval-Augmented Generation for Knowledge-based Visual Question Answering}},
  author = {Hu, Yiheng and Wang, Xiaoyang and Liu, Qing and Xu, Xiwei and Fu, Qian and Zhang, Wenjie},
  booktitle = icml,
  year = {2026}
}

@inproceedings{wang2026beyond,
  title = {{Beyond Single-View Indexing: Structure-Aware Multi-View Retrieval for Knowledge-Based VQA}},
  author = {Wang, Hao and Li, Xujia and Chen, Lei},
  booktitle = icml,
  year = {2026}
}

@inproceedings{hong2026cc,
  title = {{CC-VQA: Conflict- and Correlation-Aware Method for Mitigating Knowledge Conflict in Knowledge-Based Visual Question Answering}},
  author = {Hong, Yuyang and Gu, Jiaqi and Lou, Yujing and Fan, Lubin and Yang, Qi and Wang, Ying and Ding, Kun and Wu, Yue and Xiang, Shiming and Ye, Jieping},
  booktitle = cvpr,
  year = {2026}
}

@inproceedings{ning2026wiki,
  title = {{Wiki-R1: Incentivizing Multimodal Reasoning for Knowledge-based VQA via Data and Sampling Curriculum}},
  author = {Ning, Shan and Qiu, Longtian and He, Xuming},
  booktitle = iclr,
  year = {2026}
}

@inproceedings{wu2026promsa,
  title = {{ProMSA: Progressive Multimodal Search Agents for Knowledge-Based Visual Question Answering}},
  author = {Wu, ZhengXian and Xu, Hangrui and Shi, Kai and Chen, Zhuohong and Yu, Yunyao and Zhang, Chuanrui and Liao, Zirui and others},
  booktitle = eccv,
  year = {2026}
}

@inproceedings{zhang2026mmagent,
  title = {{MMAgent-R$^2$: Learning to Rerank and Reject for Agentic mRAG}},
  author = {Zhang, Tao and Zhang, Ziqi and Ma, Zongyang and Yang, Yuxin and Li, Bing and Yuan, Chunfeng and Rong, Kang and Rao, Fengyun and Lyu, Jing and Hu, Weiming},
  booktitle = eccv,
  year = {2026}
}

@inproceedings{zhao2025mmvu,
  title = {{MMVU: Measuring Expert-Level Multi-Discipline Video Understanding}},
  author = {Zhao, Yilun and Zhang, Haowei and Xie, Lujing and Hu, Tongyan and Gan, Guo and Long, Yitao and Hu, Zhiyuan and Chen, Weiyuan and Li, Chuhan and Xu, Zhijian and others},
  booktitle = cvpr,
  year = {2025}
}

@article{gao2026videosearcher,
  title = {{VideoSearcher: Empowering Video Deep Research with Multi-Tool Agentic Reasoning via Reinforcement Learning}},
  author = {Gao, Zhenkun and Bao, Yicheng and Peng, Jinlong and Li, Xueheng and Huang, Theo and Liu, Bangwei and Li, Kunquan and Gan, Zhenye and Hu, Tao and Xie, Chengjun and others},
  journal = {arXiv preprint arXiv:2607.02927},
  year = {2026}
}

@article{zhang2026adavdr,
  title = {{AdaVDR: Adaptive Tool Use and Reflection for Video Deep Research}},
  author = {Zhang, Xintong and Fan, Xiaomeng and Yan, Shilin and He, Ekko and Liu, Zicheng and Zou, Zijian and Zhang, Guannan and Wu, Yuwei and Gao, Zhi and Xue, Hongwei},
  journal = {arXiv preprint arXiv:2608.25559},
  year = {2026}
}

@article{martin2025wikivideo,
  title = {{WikiVideo: Article Generation from Multiple Videos}},
  author = {Martin, Alexander and Kriz, Reno and Walden, William Gantt and Sanders, Kate and Recknor, Hannah and Yang, Eugene and Ferraro, Francis and Van Durme, Benjamin},
  journal = {arXiv preprint arXiv:2504.00939},
  year = {2025}
}

@inproceedings{yang2025omgm,
  title={{OMGM: Orchestrate Multiple Granularities and Modalities for Efficient Multimodal Retrieval}},
  author={Yang, Wei and Fu, Jingjing and Wang, Rui and Wang, Jinyu and Song, Lei and Bian, Jiang},
  booktitle=acl,
  year={2025}
}

@inproceedings{li2022blip,
  title={BLIP: Bootstrapping Language-Image Pre-training for Unified Vision-Language Understanding and Generation},
  author={Li, Junnan and Li, Dongxu and Xiong, Caiming and Hoi, Steven},
  booktitle={International Conference on Machine Learning},
  pages={12888--12900},
  year={2022},
  organization={PMLR}
}
}

\maketitlesupplementary
\appendix

\section{Dataset Details}

\subsection{Entity-Grounded Video Filtering}

\begin{figure}
    \centering
    \includegraphics[width=\linewidth]{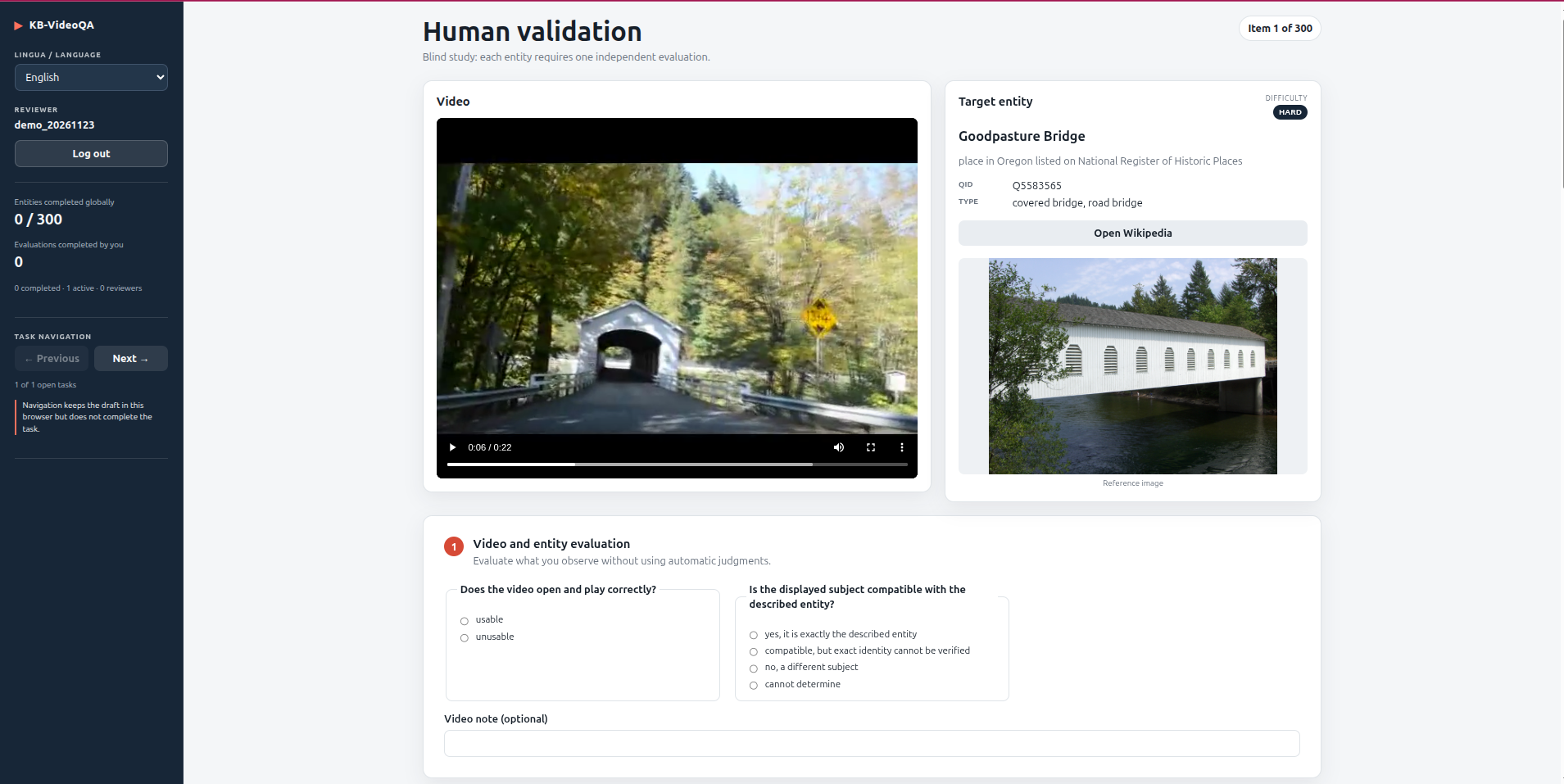}
    \vspace{-0.5cm}
    \caption{Annotation interface used during human labeling.}
    \label{fig:annotation_interface}
    \vspace{-0.2cm}
\end{figure}

\tinytit{Human-Labeled Calibration Set} To define the alignment policy later applied by the multimodal judge, we manually annotated 1,000 candidate video--entity pairs sampled from the candidate pool, using the interface shown in Fig.~\ref{fig:annotation_interface}. For each pair, the interface plays the video alongside the information later given to the judge: the Wikipedia title of the target entity, its Wikidata description and type, and a reference image from Wikipedia or Wikidata. 
These annotations provide human judgments of entity--video alignment, which are subsequently used to calibrate the multimodal judge.

For each pair, annotators first verify that the video can be played correctly and then assess whether it depicts the specific target entity. Four judgments are available: \textit{exact match}, \textit{compatible but not identifiable}, \textit{different subject}, and \textit{cannot determine}. Only exact matches are considered valid video--entity associations, ensuring that category-level similarity alone is insufficient for retention.

\tit{GEPA Calibration and Reference Images}
Table~\ref{tab:filter_quality} analyzes the effect of the loss weights $(\alpha, \beta)$ in Eq.~2 of the main paper and of the reference image provided to the judge, while keeping the judge model, and the entity metadata fixed. For each configuration, we run an independent GEPA search starting from the same hand-written instructions, removing any reference-related instruction when no reference image is supplied. Within each search, we select the instructions with the lowest validation loss and evaluate them once on the test split.

Reference images are an important visual anchor for the judge. Even without optimization, they raise $R_\text{remove}$ from 67.6\% to 76.1\% and $R_\text{keep}$ from 88.7\% to 90.2\%. After optimization, the reference-assisted judge achieves higher recall on both classes with $(0.8, 0.2)$ and $(0.9, 0.1)$, confirming that fine-grained identity judgments benefit from an explicit visual comparison with the target entity.

The loss weights, in turn, control the trade-off between rejecting misaligned pairs and preserving valid ones. With reference images, $(0.8, 0.2)$ raises $R_\text{remove}$ from 76.1\% to 87.3\% while keeping $R_\text{keep}$ nearly unchanged (89.0\% \vs 90.2\%). A stronger emphasis on rejection, \ie, $(0.9, 0.1)$, reaches the same $R_\text{remove}$ but discards more valid pairs ($R_\text{keep}$ of 85.3\%), whereas a larger $\beta$, \ie, $(0.9, 0.4)$, preserves more valid pairs (91.7\%) at the cost of a much lower $R_\text{remove}$ (77.5\%). We therefore adopt $(0.8, 0.2)$ for dataset construction, as it best balances the two objectives.

\begin{table}[t!]
\centering
\small
\caption{Entity-alignment calibration with Qwen3.5-122B-A10B. We report class recalls (\%) on 397 test pairs (71 \textit{remove}, 326 \textit{keep}). GEPA rows specify the loss weights $(\alpha,\beta)$. Bold marks the highest test recall in each column; shading marks the reference-assisted configuration used for dataset construction.}
\label{tab:filter_quality}
\vspace{-0.2cm}
\setlength{\tabcolsep}{8pt}
\begin{tabular}{@{}lcccc@{}}
\toprule
& \multicolumn{2}{c}{\textbf{w/ Reference}}
& \multicolumn{2}{c}{\textbf{w/o Reference}} \\
\cmidrule(lr){2-3}\cmidrule(lr){4-5}
\textbf{Prompt}
& $R_{\text{remove}}$ $\uparrow$
& $R_{\text{keep}}$ $\uparrow$
& $R_{\text{remove}}$ $\uparrow$
& $R_{\text{keep}}$ $\uparrow$ \\
\midrule
Initial prompt
& 76.1 & 90.2 & 67.6 & \textbf{88.7} \\
GEPA, $(0.9,0.4)$
& 77.5 & \textbf{91.7} & 81.7 & 85.3 \\
\cellcolor{OurColor}GEPA, $(0.8,0.2)$
& \cellcolor{OurColor}\textbf{87.3} & \cellcolor{OurColor}89.0
& 83.1 & 86.8 \\
GEPA, $(0.9,0.1)$
& \textbf{87.3} & 85.3 & \textbf{84.5} & 82.2 \\
\bottomrule
\end{tabular}
\vspace{-0.3cm}
\end{table}

\subsection{Video Complexity Labeling}
As described in Sec.~3.4 of the main paper, we label each video as \emph{Base} or \emph{Hard} through a model-agnostic score aggregating six measures of visual complexity: spatial detail, temporal variation, motion complexity, editing dynamics, semantic diversity, and color diversity. Here, we detail how these measures are computed and combined.

For each video, we uniformly sample up to 32 distinct frames between 4\% and 96\% of its duration, discarding the beginning and the end, which often contain title cards or fades, and decode them at $512 \times 288$ pixels. Spatial detail is computed from Sobel gradient statistics, and temporal variation from intensity differences between consecutive sampled frames. Motion complexity is estimated with Farneb\"ack optical flow~\cite{farneback2003two} at $256 \times 144$ resolution, after subtracting the median flow vector to compensate for global camera motion. Semantic diversity is measured as the cosine distance between CLIP ViT-B/32~\cite{radford2021learning} frame embeddings, and color diversity as the Bhattacharyya distance between HSV histograms. Finally, editing dynamics is derived from shot frequency and shot-duration variability, detecting shot boundaries using a custom OpenCV-based detector that compares successive frames sampled at 2~frames/s at a resolution of $256 \times 144$, with a threshold of 0.45 and a minimum shot length of 0.75\,s.

Since the measures lie on different scales, we clip each raw value $x_i(v)$ at its 5th and 95th percentiles, computed over all videos, and linearly map the resulting interval to $[0, 1]$, obtaining $\widetilde{x}_i(v)$. The final score is
\begin{equation}
\begin{gathered}
\nonumber
C(v) = \sum_{i=1}^{6} w_i\,\widetilde{x}_i(v), \\
\mathbf{w} = (0.22,\,0.22,\,0.22,\,0.15,\,0.05,\,0.14),
\end{gathered}
\label{eq:supp_video_complexity}
\end{equation}
where the weights follow the order in which the measures are listed in the first paragraph.

We compute the normalization bounds and the difficulty threshold over all 13,149 videos that passed filtering. Of these, 13,104 have at least one question–answer pair in the final dataset. Videos scoring above the 75th percentile are labeled \emph{Hard}, and the remaining ones \emph{Base}; all QA pairs inherit the label of their video. The labels thus depend only on visual content and not on model accuracy. Nevertheless, they are consistent with model behavior: single-frame retrieval degrades on \emph{Hard} videos (Table~3 of the main paper), and shuffling frame order mainly affects this subset (Table~\ref{tab:temporal_order}).

\subsection{Question--Answer Generation}
\tinytit{QA Generation Prompt}
\label{app:qa_prompt}
We use Claude Sonnet 4.5~\cite{anthropic2025claudesonnet45} to generate questions, answers, and supporting evidence for each retained video--entity pair. We set the temperature to 0.2 and the output-token limit to $\max(1600,320N)$, where $N$ is the requested number of QA pairs. The user message includes selected video frames followed by the text shown below. 
Named fields in braces denote input values; \texttt{\{qa\_count\}} corresponds to $N$.

\begin{promptbox}{QA Generation Prompt}
\raggedright
\textnormal{\footnotesize\bfseries System message}\par
You generate factual benchmark data for knowledge-based video question answering.\par
\smallskip
The user gives you:\par
1. Selected frames from the video.\par
2. Wikipedia text for the entity associated with that video.\par
\smallskip
Create the requested number of distinct open-ended questions and short answers. Each question should refer to the Wikipedia content at a broad level. Each answer must come from the Wikipedia text. The video already represents the entity instance.\par
\smallskip
Rules:\par
- Do not ask yes/no questions.\par
- Do not ask multiple-choice questions.\par
- Do not ask a question answerable from the visual content alone.\par
- Do not name the exact Wikipedia entity in the question.\par
- Do not include species names, scientific names, proper names, titles, places, or other highly specific identifiers from the Wikipedia page in the question.\par
- Phrase the question so that the question alone would not make the Wikipedia page trivially retrievable. Use broad visual descriptions such as \char34\relax this bird\char34\relax , \char34\relax this insect\char34\relax , \char34\relax this building\char34\relax , \char34\relax this device\char34\relax , or \char34\relax the object being shown\char34\relax .\par
- Do not include the answer in the question. The question must not contain the exact answer phrase or its main content words.\par
- The answer must be short, factual, and directly supported by the Wikipedia text.\par
- Return strict JSON only, with key \char34\relax qa\_pairs\char34\relax . Its value must be a list of objects with keys: question, answer, evidence.\par

\medskip
\textnormal{\footnotesize\bfseries User message}\par
Entity metadata:\par
- Wikipedia title: \{wikipedia\_title\}\par
- Wikidata label: \{wikidata\_label\}\par
- Wikidata description: \{wikidata\_description\}\par
\smallskip
Wikipedia context: \{wikipedia\_context\}\par
\smallskip
Generate exactly \{qa\_count\} benchmark QA pairs.\par
\smallskip
The question should refer to the visible subject/action/context only in broad terms. Do not mention the exact Wikipedia title, Wikidata label, species name, scientific name, proper name, place name, or other distinctive identifier from the metadata/context in the question. The question alone should not make it trivial to retrieve this Wikipedia page, but the answer must still be directly supported by the Wikipedia context above. Do not include the answer in the question: the question must not contain the answer phrase or the main content words from the answer.\par
\smallskip
Return strict JSON only:\par
\{\par
\hspace*{1.0em}\char34\relax qa\_pairs\char34\relax : [\par
\hspace*{2.0em}\{\par
\hspace*{3.0em}\char34\relax question\char34\relax : \char34\relax ...\char34\relax ,\par
\hspace*{3.0em}\char34\relax answer\char34\relax : \char34\relax ...\char34\relax ,\par
\hspace*{3.0em}\char34\relax evidence\char34\relax : \char34\relax supporting passage used to generate the question and answer pair\char34\relax \par
\hspace*{2.0em}\}\par
\hspace*{1.0em}]\par
\}\par
\end{promptbox}

\tit{Number of QAs per document}
We adapt the number of generated questions to the amount of information available in each article: for an article of $W$ words, we generate $n(W) = \min(15, \max(2, \lceil 5\sqrt{W/1000}\,\rceil))$ questions, with a minimum of two for nonempty articles. This sublinear schedule allows information-rich articles to contribute more questions while preventing particularly long pages from dominating the dataset.

\subsection{Dataset Statistics and Analysis}

\tinytit{Entity Provenance} 
Table~\ref{tab:supp-entity-origin} reports the source of the entities in \ours. Most entities (58.7\%) belong to both the Encyclopedic-VQA and InfoSeek entity sets, while 17.4\% come exclusively from Wikidata.

\begin{table}[t]
\caption{Provenance of the entities in \ours. We report the number of entities and associated QA pairs for each source.}
\label{tab:supp-entity-origin}
\vspace{-0.2cm}
\centering
\footnotesize
\setlength{\tabcolsep}{0.8em}
\resizebox{\linewidth}{!}{
\begin{tabular}{lcccc}
\toprule
\textbf{Source} & \textbf{\# Entities} & \textbf{(\%)} & \textbf{\# QAs} & \textbf{(\%)} \\
\midrule
InfoSeek only & 1,037 & 9.7 & 7,635 & 7.0 \\
E-VQA only & 1,515 & 14.2 & 16,786 & 15.5 \\
Both inventories & 6,269 & 58.7 & 74,532 & 68.7 \\
Wikidata only & 1,857 & 17.4 & 9,588 & 8.8 \\
\midrule
\textbf{Total} & \textbf{10,678} & \textbf{100.0} & \textbf{108,541} & \textbf{100.0} \\
\bottomrule
\end{tabular}
}
\vspace{-0.4cm}
\end{table}

\begin{figure}[t]
\centering
\includegraphics[width=0.85\linewidth]{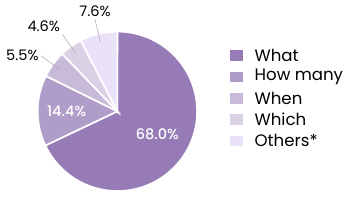}
\vspace{-0.2cm}
\caption{Distribution of question forms in \ours, determined by the leading interrogative expression (108,541 questions). $^{*}$Others groups \textit{Who/whom/whose} (1.9\%), \textit{How long} (1.8\%), \textit{Other how} (1.7\%), \textit{Where} (1.0\%), \textit{How much} (1.0\%), \textit{Why} (0.3\%), and remaining forms (0.1\%).}
\label{fig:supp-question-forms}
\vspace{-0.3cm}
\end{figure}

\tit{Question Forms}
Fig.~\ref{fig:supp-question-forms} reports the distribution of questions by their leading interrogative expression. Most questions begin with \textit{What} (68.0\%), followed by \textit{How many} (14.4\%), while \textit{When} and \textit{Which} account for smaller proportions. These lexical forms, however, only partially reflect the information requested, since \textit{What} questions may ask about dates, quantities, attributes, or other facts. We therefore complement this analysis with the semantic types described below.

\begin{table}[t]
\vspace{+0.1cm}
\caption{Distribution of automatically inferred question semantic types in \ours. Categories are estimated from question patterns and reference answers and do not represent exhaustive semantic annotations.}
\label{tab:supp-semantic-types}
\vspace{-0.2cm}
\centering
\normalsize
\setlength{\tabcolsep}{0.95em}
\begin{tabular*}{\linewidth}{@{\extracolsep{\fill}}lcc}
\toprule
\textbf{Semantic Type} & \textbf{\# QAs} & \textbf{Share (\%)} \\
\midrule
Counts and measurements & 38,076 & 35.1 \\
Dates and temporal references & 16,551 & 15.2 \\
Categories, attributes and terms & 15,907 & 14.7 \\
Organizations & 3,257 & 3.0 \\
Places and spatial positions & 3,131 & 2.9 \\
Explanations and functions & 2,794 & 2.6 \\
People and characters & 2,345 & 2.2 \\
Other named items & 1,712 & 1.6 \\
Biological taxa & 1,209 & 1.1 \\
Unresolved residual text & 23,559 & 21.7 \\
\midrule
\textbf{Total} & \textbf{108,541} & \textbf{100.0} \\
\bottomrule
\end{tabular*}
\vspace{-0.35cm}
\end{table}

\tit{Question Semantic Types} 
To characterize the information requested beyond the lexical form of the questions, we automatically assign each question a semantic type, combining interrogative patterns with named-entity recognition on the reference answer. For instance, \emph{counts and measurements} cover counts, physical quantities, percentages, ages, and durations, while \emph{dates and temporal references} cover dates, years, seasons, and historical periods. Questions that match no category are kept as \emph{unresolved} rather than forced into one.
As shown in Table~\ref{tab:supp-semantic-types}, counts and measurements form the largest category (35.1\%), followed by dates and temporal references (15.2\%) and categories, attributes, and terms (14.7\%). Together, these three types cover about 65\% of the questions, confirming that \ours mainly targets fine-grained factual knowledge, such as quantities, dates, and specific properties of the entity, which is rarely observable in the video and is sparsely represented in pre-training data. The remaining questions span organizations, places, explanations, people, and biological taxa, while 21.7\% remain unresolved. A single semantic label can also capture only part of what a question asks: for example, one question asks both who introduced a zoological classification and in which year, requiring a person and a date in the same answer. As the labels are automatically inferred, this analysis should be read as an approximate characterization of the knowledge required by \ours.

\begin{table}[t]
\caption{Impact of visual information on \ours. We report answer accuracy (\%) of Qwen3.5-9B~\cite{qwen35blog} under different input configurations, without external retrieval.}
\label{tab:supp_entity_name}
\vspace{-0.2cm}
\centering
\normalsize
\setlength{\tabcolsep}{0.7em}
\begin{tabular*}{\linewidth}{@{\extracolsep{\fill}}lccc}
\toprule
\textbf{Inference Input} & \textbf{All} & \textbf{Base} & \textbf{Hard} \\
\midrule
Question only & 15.9 & 16.7 & 13.9 \\
Question + GT entity name & 30.4 & 31.5 & 27.6 \\
Question + Video & 27.4 & 28.0 & 25.7 \\
\bottomrule
\end{tabular*}
\vspace{-0.4cm}
\end{table}

\begin{figure}[t]
\centering
\includegraphics[width=\linewidth]{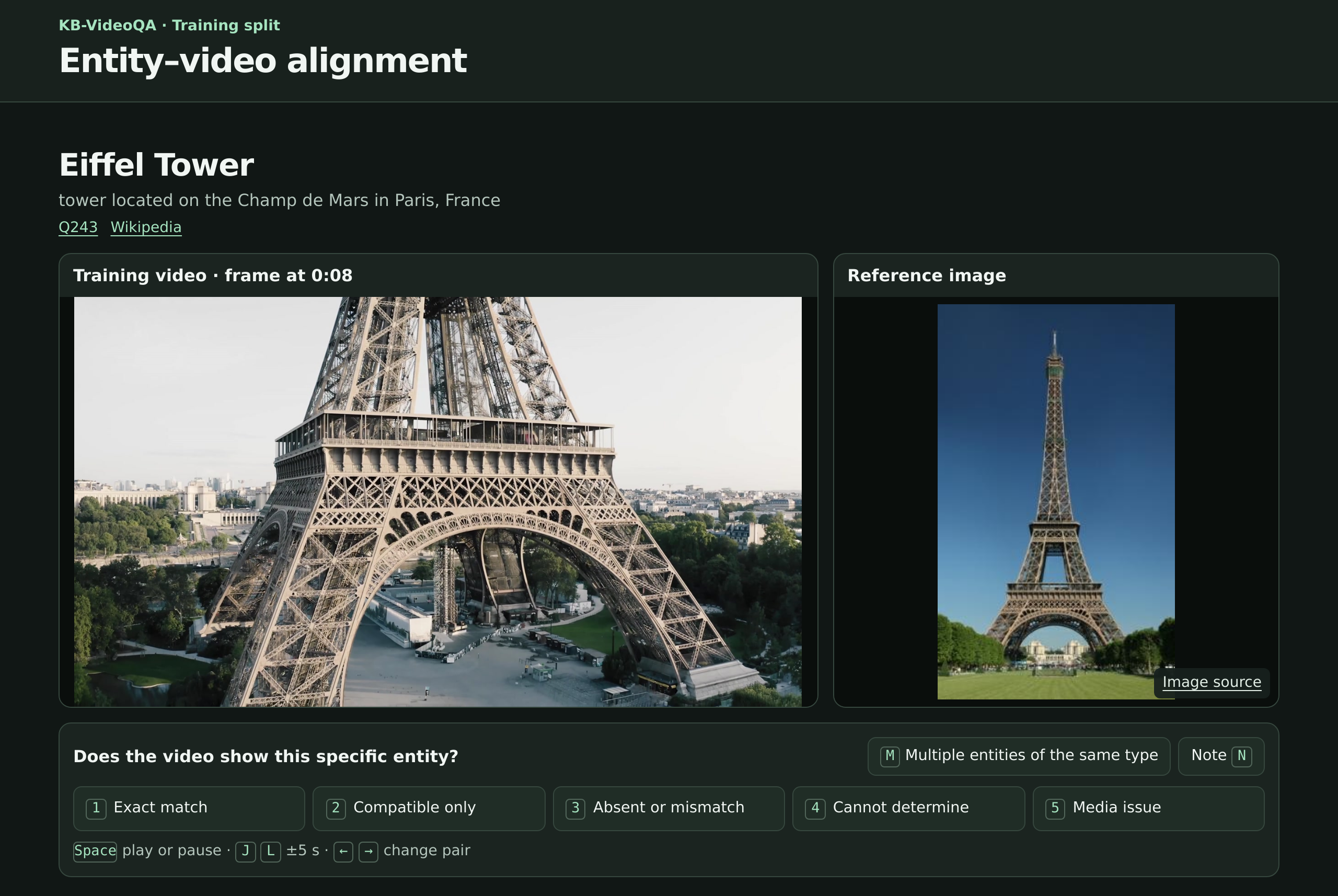}
\vspace{-0.5cm}
\caption{Manual entity--video alignment interface. The annotator compares the video with a reference image and metadata for the target Wikidata entity to assess whether its specific identity can be established from the video.}
\label{fig:human_annotation}
\vspace{-0.5cm}
\end{figure}

\tit{Manual Entity--Video Alignment Audit} While the multimodal judge achieves high recall on both classes during calibration (Table~\ref{tab:filter_quality}), we further investigate whether this translates into reliable video--entity associations in the final dataset. Since these associations also provide supervision for retriever fine-tuning, ensuring their correctness in the training split is particularly important. To this end, we manually inspect 615 video--entity pairs randomly sampled from the training split, including 442 Base and 173 Hard pairs.
As illustrated in Fig.~\ref{fig:human_annotation}, two human annotators examined each video alongside a reference image, the target entity name, and its Wikidata metadata. We adopted a strict evaluation criterion: a pair was considered correct only if both annotators confirmed that the specific target entity could be unambiguously identified in the video. Any pair for which at least one annotator did not provide an exact-match verdict was counted as incorrect, including cases involving multiple entities of the same type.

Overall, 590 of the 615 inspected pairs (95.9\%) satisfied this criterion. The remaining 25 pairs were rejected, including 15 flagged for containing multiple entities of the same type. The exact-match rate reaches 96.8\% on Base videos and 93.6\% on Hard videos. These results provide further evidence of the reliability of the entity--video associations retained by our construction pipeline, even under a conservative evaluation protocol requiring agreement between both annotators.

\section{Additional Experimental Results}

In this section, we complement the main-paper experiments with additional analyses of WikiVideoQA. We first assess the importance of visual information and investigate whether questions alone reveal the target entity. We then extend our evaluation to additional video language models and assess the generalization of our retrieval-augmented pipeline on Video SimpleQA~\cite{cao2026video}. Finally, we examine the impact of temporal frame order on retrieval and analyze answer accuracy across different entity categories.

\subsection{Impact of Visual Information}
\tinytit{Answering under Different Input Settings} To assess the role of the video in \ours, we evaluate Qwen3.5-9B~\cite{qwen35blog} without retrieval under three input configurations (Table~\ref{tab:supp_entity_name}). In the \textit{Question only} setting, the model receives only the question and must answer using its parametric knowledge, without access to the video or the target entity name. In \textit{Question + GT entity name}, we also provide the ground-truth Wikipedia entity name, removing the need for visual entity identification while still requiring the model to recall the relevant encyclopedic knowledge. Finally, \textit{Question + Video} corresponds to the standard VideoQA setting, where the model receives the question and video and must identify the entity before answering.

Removing the video substantially reduces accuracy from 27.4\% to 15.9\%, a drop of 11.5 percentage points, showing that the question alone provides insufficient information to answer most examples. 
Conversely, providing the entity name raises accuracy to 30.4\%, only 3.0 points above the video setting. Hence, even when the entity is known, the model fails on most questions, showing that the main bottleneck lies in recalling long-tail knowledge rather than in identifying the entity, which motivates the use of retrieval (\cf the 97.9\% accuracy with the oracle page in Table~5 of the main paper).

\begin{table}[t]
\caption{Additional VideoQA results on \ours with the 200k and 2M knowledge bases. We report answer accuracy (\%) on the full test set (All) and on its Base and Hard subsets. Retrieval-augmented models receive the top-3 documents retrieved by the fine-tuned Qwen3-VL-Embedding-8B~\cite{qwenembed}.}
\label{tab:accuracy_retrieval}
\vspace{-0.2cm}
\centering
\footnotesize
\setlength{\tabcolsep}{0.18em}
\resizebox{\linewidth}{!}{
\begin{tabular}{l c ccc ccc}
\toprule
& & \multicolumn{3}{c}{\textbf{KB: 200k}} & \multicolumn{3}{c}{\textbf{KB: 2M}} \\
\cmidrule(lr){3-5} \cmidrule(lr){6-8}
\textbf{Model} & \textbf{Retrieval} & All & Base & Hard & All & Base & Hard \\
\midrule
\rowcolor{lightgray}
\multicolumn{8}{l}{\textit{Models without retrieval}} \\
Video-LLaVA-7B~\cite{lin2024video} & \xmark & 15.8 & 16.2 & 14.8 & 15.8 & 16.2 & 14.8 \\
VideoChat2-HD-7B~\cite{li2024mvbench} & \xmark & 17.4 & 18.3 & 15.2 & 17.4 & 18.3 & 15.2 \\
LLaVA-OneVision-7B~\cite{li2024llava} & \xmark & 17.9 & 18.3 & 16.8 & 17.9 & 18.3 & 16.8 \\
Molmo2-8B~\cite{clark2026molmo2} & \xmark & 22.9 & 23.6 & 21.1 & 22.9 & 23.6 & 21.1 \\
\midrule
\rowcolor{lightgray}
\multicolumn{8}{l}{\textit{Retrieval-augmented models}} \\
\rowcolor{OurColor!50}
Video-LLaVA-7B~\cite{lin2024video} & \cmark & 14.0 & 14.3 & 13.4 & 11.5 & 11.6 & 11.3 \\
\rowcolor{OurColor!50}
VideoChat2-HD-7B~\cite{li2024mvbench} & \cmark & 18.2 & 17.2 & 20.4 & 14.6 & 13.7 & 16.8 \\
\rowcolor{OurColor!50}
LLaVA-OneVision-7B~\cite{li2024llava} & \cmark & 14.5 & 14.1 & 15.5 & 11.5 & 11.4 & 11.8 \\
\rowcolor{OurColor!50}
Molmo2-8B~\cite{clark2026molmo2} & \cmark & 49.8 & 50.1 & 49.3 & 42.9 & 42.8 & 43.2 \\
\bottomrule
\end{tabular}
}
\vspace{-0.5cm}
\end{table}

\tit{Question-Only Entity Identification} To further investigate whether the generated questions inadvertently reveal the target entity, we evaluate an additional setting in which Qwen3.5-9B~\cite{qwen35blog} is asked to identify the referenced Wikipedia entity using only the question text. Unlike the previous experiment, the model is not required to answer the question, but to predict the entity itself. We evaluate its predictions using normalized exact matching against the reference Wikipedia title, English Wikidata label, and English Wikidata aliases. The model correctly identifies the entity in only 436 out of 10,876 questions (4.01\%), indicating that the questions rarely contain sufficient clues to recover the exact entity without visual evidence. Some exceptions occur when the question includes particularly informative descriptions; for example, given \textit{``What safety measure does this arachnid take before jumping?''}, the model correctly predicts \textit{Jumping spider} (Q11687). Overall, this analysis further supports the importance of visual grounding in \ours and suggests that direct entity leakage through the question text is limited.

\subsection{Other Video Language Models Benchmarking}
\tinytit{Results and Discussion} Table~\ref{tab:accuracy_retrieval} extends the evaluation in Table~4 of the main paper with additional video language models, using the same experimental setup and retrieval pipeline. Without retrieval, these models achieve relatively low accuracy, ranging from 15.8\% to 22.9\%, further highlighting the difficulty of answering encyclopedic questions using parametric knowledge alone. Introducing external knowledge substantially improves Molmo2-8B, whose accuracy increases from 22.9\% to 49.8\% on the 200k knowledge base. However, the improvements are not uniform: Video-LLaVA and LLaVA-OneVision perform worse with retrieval, suggesting that the ability to effectively exploit retrieved documents varies considerably across models. As observed in the main experiments, increasing the knowledge base size to 2M generally reduces retrieval-augmented accuracy, reflecting the additional difficulty of retrieving relevant evidence from a larger collection. Overall, these results reinforce the importance of external knowledge for encyclopedic VideoQA, while highlighting that retrieval quality alone does not guarantee improved answer generation.

\subsection{Experiments on Video SimpleQA}
\tinytit{Experimental Setup} To investigate whether the retrieval supervision provided by \ours transfers to an external benchmark, we evaluate on Video SimpleQA~\cite{cao2026video}, without any fine-tuning on its data. We compare three configurations: no retrieval, zero-shot retrieval with Qwen3-VL-Embedding-8B~\cite{qwenembed}, and retrieval with the same backbone fine-tuned on \ours training split using LoRA. Since Video SimpleQA does not provide a knowledge base for retrieval, we use the 200k and 2M Wikipedia knowledge bases introduced with \ours. Unlike our benchmark, however, we cannot guarantee that these collections contain the documents needed to answer all Video SimpleQA questions. For both retrieval configurations, we adopt AKS~\cite{aks}, the best-performing frame selection strategy in Table~5 of the main paper, to select up to 16 question-relevant frames. The question is used exclusively for frame selection, while the embedding model encodes the selected frames without question text or ground-truth entity information. Each retriever retrieves the top three Wikipedia pages using its corresponding index. 
We employ Qwen3-VL-8B-Instruct~\cite{qwen3vl} as the unchanged generator, receiving the question, 64 sampled video frames, and the retrieved documents when available. Since we adapt Video SimpleQA to our retrieval-augmented setting, we also adopt the same Qwen3.5-4B~\cite{qwen35blog} answer judge used throughout our experiments, ensuring a consistent evaluation protocol across benchmarks. This differs from the original Video SimpleQA evaluation, which uses the proprietary model GPT-4o-0806; our accuracy scores are not directly comparable with the published results. Retrieval recall cannot be measured because Video SimpleQA does not provide reference Wikipedia pages.
\begin{table}[t!]
\caption{Cross-benchmark evaluation on Video SimpleQA~\cite{cao2026video}. Best results are in \textbf{bold}.}
\label{tab:videosimpleqa_transfer}
\vspace{-0.2cm}
\centering
\footnotesize
\setlength{\tabcolsep}{0.99em}
\resizebox{0.85\linewidth}{!}{
\begin{tabular}{lcc}
\toprule
\textbf{Retrieval Strategy} & \textbf{KB: 200k} & \textbf{KB: 2M} \\
\midrule
No retrieval & 36.1 & 36.1 \\
Zero-shot retrieval + AKS & 37.6 & 39.6 \\
\rowcolor{OurColor!50}
Fine-tuned retrieval + AKS & \textbf{40.9} & \textbf{43.8} \\
\bottomrule
\end{tabular}
}
\vspace{-0.2cm}
\end{table}

\tit{Results and Discussion} Table~\ref{tab:videosimpleqa_transfer} reports accuracy over all 1,504 released QA pairs. Zero-shot retrieval improves over the no-retrieval baseline by 1.5 and 3.5 percentage points with the 200k and 2M knowledge bases, respectively. Using the retriever fine-tuned on \ours increases these gains to 4.8 and 7.7 points, more than doubling the improvement obtained with zero-shot retrieval. The best configuration reaches 43.8\% accuracy, compared with 36.1\% without retrieval, suggesting that the retrieval supervision provided by \ours can benefit downstream question answering on an external benchmark. Interestingly, the 2M knowledge base yields higher accuracy than the 200k one, reversing the trend observed on \ours. A possible explanation is document coverage: while both knowledge bases contain all reference entities of \ours, the smaller collection was constructed specifically around these entities and may lack relevant pages for Video SimpleQA, whereas the larger collection potentially covers more of them. This hypothesis cannot be verified without reference documents for the external benchmark.

\subsection{Impact of Temporal Order on Retrieval}
\label{sec:supp_temporal_order}

\begin{table}[t]
\caption{Impact of temporal frame order on retrieval in \ours on retrieval recall @k. Best results are in \textbf{bold}.}
\label{tab:temporal_order}
\vspace{-0.2cm}
\centering
\footnotesize
\setlength{\tabcolsep}{0.35em}
\resizebox{\linewidth}{!}{
\begin{tabular}{l ccccc cc}
\toprule
& \multicolumn{5}{c}{\textbf{All}} & \multicolumn{2}{c}{\textbf{R@3}} \\
\cmidrule(lr){2-6} \cmidrule(lr){7-8}
\textbf{Frame Order} & R@1 & R@3 & R@5 & R@10 & R@20 & Base & Hard \\
\midrule
Ordered & \textbf{19.6} & \textbf{31.6} & \textbf{37.6} & \textbf{44.6} & \textbf{50.7} & \textbf{30.3} & \textbf{34.7} \\
Shuffled & 18.4 & 29.5 & 35.5 & 42.7 & 49.5 & 28.9 & 31.2 \\
\midrule
$\Delta$ & $-$1.2 & $-$2.1 & $-$2.1 & $-$1.9 & $-$1.2 & $-$1.4 & $-$3.5 \\
\bottomrule
\end{tabular}
}
\vspace{-0.4cm}
\end{table}

\tit{Experimental Setup} 
To assess whether the retriever exploits the temporal structure of videos, we compare two configurations of the fine-tuned Qwen3-VL-Embedding-8B~\cite{qwenembed} that receive the same 16 uniformly sampled frames. In \textit{Ordered}, frames are encoded in their chronological order, while in \textit{Shuffled} they are randomly permuted, and their timestamps are reassigned according to the new order, so that the original sequence cannot be recovered. Both configurations share the same checkpoint, document embeddings, and index, so that frame order is the only varying factor. We use uniform sampling to decouple the effect of order from frame selection, and report Recall@k on the full test set with the 2M knowledge base.

\tit{Results and Discussion} 
As shown in Table~\ref{tab:temporal_order}, shuffling consistently reduces retrieval performance, lowering R@3 from 31.6\% to 29.5\%, with similar drops at other depths. The effect is more than twice as large on Hard videos ($-$3.5 points) as on Base ones ($-$1.4 points), suggesting that chronological order is particularly useful when the entity must be recognized through motion, viewpoint changes, or scene transitions. Nevertheless, the limited overall drop indicates that retrieval mainly relies on the content of individual frames.

\begin{table*}[t]
\centering
\caption{Answer accuracy by entity type on WikiVideoQA. We compare medium-scale models without retrieval and with the top-3 documents from the 200k knowledge base.
$n$ counts questions in each setting.
Darker blue denotes higher accuracy on a shared 0--70\% scale.
\textbf{Bold} and \underline{underlining} mark the best and second-best displayed scores within each section and column.}
\vspace{-0.2cm}
\label{tab:entity_accuracy}
\begingroup
\definecolor{EntityHeatColor}{RGB}{131,203,255}
\newcommand{\entityacc}[2]{\cellcolor{EntityHeatColor!#1}#2}
\footnotesize
\setlength{\tabcolsep}{3pt}
\renewcommand{\arraystretch}{1.12}
\begin{tabular*}{\textwidth}{@{\extracolsep{\fill}}l*{9}{c}@{\hspace{6pt}}c@{}}
\toprule
\textbf{Model} & \shortstack{People} & \shortstack{Animals} & \shortstack{Plants \&\\other org.} & \shortstack{Monuments\\\& buildings} & \shortstack{Geographic\\places} & \shortstack{Vehicles \&\\transport} & \shortstack{Sports \&\\physical act.} & \shortstack{Arts \&\\entertain.} & \shortstack{Other /\\unclassified} & \shortstack{Overall} \\
$n$ & 2\,116 & 2\,133 & 219 & 898 & 740 & 566 & 293 & 422 & 3\,489 & 10\,876 \\
\midrule
\rowcolor{lightgray}
\multicolumn{11}{l}{\textit{Models without retrieval}} \\
\addlinespace[2pt]
Video-LLaVA-7B~\cite{lin2024video} & \entityacc{17.42}{12.2} & \entityacc{22.91}{16.0} & \entityacc{27.40}{19.2} & \entityacc{15.27}{10.7} & \entityacc{17.95}{12.6} & \entityacc{17.16}{12.0} & \entityacc{29.74}{20.8} & \entityacc{21.67}{15.2} & \entityacc{28.33}{19.8} & \entityacc{22.54}{15.8} \\
VideoChat2-HD-7B~\cite{li2024mvbench} & \entityacc{18.57}{13.0} & \entityacc{28.73}{20.1} & \entityacc{29.35}{20.5} & \entityacc{15.75}{11.0} & \entityacc{20.46}{14.3} & \entityacc{19.69}{13.8} & \entityacc{35.59}{24.9} & \entityacc{18.28}{12.8} & \entityacc{30.18}{21.1} & \entityacc{24.90}{17.4} \\
LLaVA-OneVision-7B~\cite{li2024llava} & \entityacc{18.90}{13.2} & \entityacc{29.27}{20.5} & \entityacc{34.57}{24.2} & \entityacc{18.77}{13.1} & \entityacc{23.75}{16.6} & \entityacc{15.90}{11.1} & \entityacc{24.87}{17.4} & \entityacc{23.70}{16.6} & \entityacc{30.71}{21.5} & \entityacc{25.55}{17.9} \\
VideoLLaMA3-7B~\cite{zhang2025videollama3} & \entityacc{21.94}{15.4} & \entityacc{26.66}{18.7} & \entityacc{34.57}{24.2} & \entityacc{18.14}{12.7} & \entityacc{22.78}{15.9} & \entityacc{17.42}{12.2} & \entityacc{26.33}{18.4} & \entityacc{22.68}{15.9} & \entityacc{28.70}{20.1} & \entityacc{24.94}{17.5} \\
Qwen2.5-VL-7B~\cite{bai2025qwen25vltechnicalreport} & \entityacc{24.37}{17.1} & \entityacc{36.43}{25.5} & \entityacc{34.57}{24.2} & \entityacc{22.43}{15.7} & \entityacc{26.83}{18.8} & \entityacc{25.49}{17.8} & \entityacc{34.13}{23.9} & \entityacc{33.85}{23.7} & \entityacc{36.85}{25.8} & \entityacc{31.64}{22.1} \\
InternVL3.5-8B~\cite{wang2025internvl3} & \entityacc{20.39}{14.3} & \entityacc{31.88}{22.3} & \entityacc{35.88}{25.1} & \entityacc{19.73}{13.8} & \entityacc{23.75}{16.6} & \entityacc{19.94}{14.0} & \entityacc{30.72}{21.5} & \entityacc{26.74}{18.7} & \entityacc{34.76}{24.3} & \entityacc{28.24}{19.8} \\
Qwen3-VL-8B~\cite{qwen3vl} & \entityacc{29.30}{\underline{20.5}} & \entityacc{43.13}{\underline{30.2}} & \entityacc{43.71}{30.6} & \entityacc{29.11}{\underline{20.4}} & \entityacc{31.85}{22.3} & \entityacc{31.04}{\textbf{21.7}} & \entityacc{39.49}{27.6} & \entityacc{33.85}{23.7} & \entityacc{44.30}{31.0} & \entityacc{37.82}{26.5} \\
GLM-4.6V-9B Flash~\cite{hong2025glm} & \entityacc{29.17}{20.4} & \entityacc{46.01}{\textbf{32.2}} & \entityacc{41.10}{28.8} & \entityacc{29.43}{\textbf{20.6}} & \entityacc{38.42}{\textbf{26.9}} & \entityacc{25.74}{18.0} & \entityacc{47.29}{\underline{33.1}} & \entityacc{42.32}{\textbf{29.6}} & \entityacc{45.12}{\underline{31.6}} & \entityacc{39.30}{\textbf{27.5}} \\
Molmo2-8B~\cite{clark2026molmo2} & \entityacc{23.97}{16.8} & \entityacc{34.63}{24.2} & \entityacc{44.36}{\underline{31.1}} & \entityacc{20.84}{14.6} & \entityacc{27.99}{19.6} & \entityacc{24.73}{17.3} & \entityacc{39.01}{27.3} & \entityacc{30.81}{21.6} & \entityacc{41.03}{28.7} & \entityacc{32.67}{22.9} \\
Qwen3.5-9B~\cite{qwen35blog} & \entityacc{29.44}{\textbf{20.6}} & \entityacc{41.46}{29.0} & \entityacc{51.53}{\textbf{36.1}} & \entityacc{28.48}{19.9} & \entityacc{34.17}{\underline{23.9}} & \entityacc{30.79}{\underline{21.6}} & \entityacc{47.78}{\textbf{33.4}} & \entityacc{35.21}{\underline{24.6}} & \entityacc{47.66}{\textbf{33.4}} & \entityacc{39.12}{\underline{27.4}} \\
Gemma 4-12B~\cite{team2026gemma} & \entityacc{18.36}{12.9} & \entityacc{33.02}{23.1} & \entityacc{41.75}{29.2} & \entityacc{20.84}{14.6} & \entityacc{24.71}{17.3} & \entityacc{21.45}{15.0} & \entityacc{39.49}{27.6} & \entityacc{27.08}{19.0} & \entityacc{37.06}{25.9} & \entityacc{29.41}{20.6} \\
\midrule
\rowcolor{lightgray}
\multicolumn{11}{l}{\textit{Retrieval-augmented models (KB: 200k)}} \\
\addlinespace[2pt]
\cellcolor{OurColor!50}Video-LLaVA-7B~\cite{lin2024video} & \entityacc{10.94}{7.7} & \entityacc{25.21}{17.6} & \entityacc{15.66}{11.0} & \entityacc{19.89}{13.9} & \entityacc{19.50}{13.6} & \entityacc{23.47}{16.4} & \entityacc{23.40}{16.4} & \entityacc{20.65}{14.5} & \entityacc{21.95}{15.4} & \entityacc{20.05}{14.0} \\
\cellcolor{OurColor!50}VideoChat2-HD-7B~\cite{li2024mvbench} & \entityacc{28.69}{20.1} & \entityacc{23.40}{16.4} & \entityacc{21.53}{15.1} & \entityacc{27.20}{19.0} & \entityacc{18.73}{13.1} & \entityacc{29.03}{20.3} & \entityacc{25.35}{17.7} & \entityacc{34.87}{24.4} & \entityacc{25.75}{18.0} & \entityacc{25.93}{18.2} \\
\cellcolor{OurColor!50}LLaVA-OneVision-7B~\cite{li2024llava} & \entityacc{18.77}{13.1} & \entityacc{20.98}{14.7} & \entityacc{26.74}{18.7} & \entityacc{24.98}{17.5} & \entityacc{17.76}{12.4} & \entityacc{23.22}{16.3} & \entityacc{16.58}{11.6} & \entityacc{19.63}{13.7} & \entityacc{20.96}{14.7} & \entityacc{20.72}{14.5} \\
\cellcolor{OurColor!50}VideoLLaMA3-7B~\cite{zhang2025videollama3} & \entityacc{27.07}{19.0} & \entityacc{44.98}{31.5} & \entityacc{39.79}{27.9} & \entityacc{37.07}{25.9} & \entityacc{41.51}{29.1} & \entityacc{39.63}{27.7} & \entityacc{27.79}{19.5} & \entityacc{49.09}{34.4} & \entityacc{35.95}{25.2} & \entityacc{37.02}{25.9} \\
\cellcolor{OurColor!50}Qwen2.5-VL-7B~\cite{bai2025qwen25vltechnicalreport} & \entityacc{46.38}{32.5} & \entityacc{68.78}{48.1} & \entityacc{56.75}{39.7} & \entityacc{58.38}{40.9} & \entityacc{63.51}{44.5} & \entityacc{62.34}{43.6} & \entityacc{78.01}{54.6} & \entityacc{73.12}{51.2} & \entityacc{67.80}{47.5} & \entityacc{62.73}{43.9} \\
\cellcolor{OurColor!50}InternVL3.5-8B~\cite{wang2025internvl3} & \entityacc{56.04}{39.2} & \entityacc{73.94}{51.8} & \entityacc{63.93}{\underline{44.7}} & \entityacc{60.29}{42.2} & \entityacc{70.66}{49.5} & \entityacc{68.40}{47.9} & \entityacc{80.94}{56.7} & \entityacc{74.14}{51.9} & \entityacc{71.12}{49.8} & \entityacc{67.91}{47.5} \\
\cellcolor{OurColor!50}Qwen3-VL-8B~\cite{qwen3vl} & \entityacc{55.43}{38.8} & \entityacc{77.63}{\underline{54.3}} & \entityacc{59.36}{41.6} & \entityacc{63.63}{44.5} & \entityacc{77.03}{\underline{53.9}} & \entityacc{76.22}{\textbf{53.4}} & \entityacc{88.25}{\underline{61.8}} & \entityacc{79.55}{55.7} & \entityacc{78.94}{\underline{55.3}} & \entityacc{72.45}{\underline{50.7}} \\
\cellcolor{OurColor!50}GLM-4.6V-9B Flash~\cite{hong2025glm} & \entityacc{58.87}{\underline{41.2}} & \entityacc{74.61}{52.2} & \entityacc{62.62}{43.8} & \entityacc{63.63}{44.5} & \entityacc{76.64}{53.6} & \entityacc{73.70}{51.6} & \entityacc{87.76}{61.4} & \entityacc{82.60}{\textbf{57.8}} & \entityacc{77.26}{54.1} & \entityacc{72.01}{50.4} \\
\cellcolor{OurColor!50}Molmo2-8B~\cite{clark2026molmo2} & \entityacc{56.78}{39.7} & \entityacc{77.36}{54.2} & \entityacc{61.32}{42.9} & \entityacc{62.36}{43.7} & \entityacc{73.36}{51.4} & \entityacc{73.45}{51.4} & \entityacc{79.96}{56.0} & \entityacc{78.20}{54.7} & \entityacc{76.69}{53.7} & \entityacc{71.21}{49.8} \\
\cellcolor{OurColor!50}Qwen3.5-9B~\cite{qwen35blog} & \entityacc{60.22}{\textbf{42.2}} & \entityacc{78.30}{\textbf{54.8}} & \entityacc{72.41}{\textbf{50.7}} & \entityacc{67.93}{\textbf{47.6}} & \entityacc{79.54}{\textbf{55.7}} & \entityacc{74.71}{\underline{52.3}} & \entityacc{91.66}{\textbf{64.2}} & \entityacc{80.57}{\underline{56.4}} & \entityacc{82.50}{\textbf{57.8}} & \entityacc{75.50}{\textbf{52.9}} \\
\cellcolor{OurColor!50}Gemma 4-12B~\cite{team2026gemma} & \entityacc{52.32}{36.6} & \entityacc{77.03}{53.9} & \entityacc{63.27}{44.3} & \entityacc{66.02}{\underline{46.2}} & \entityacc{77.03}{\underline{53.9}} & \entityacc{71.43}{50.0} & \entityacc{87.76}{61.4} & \entityacc{79.55}{55.7} & \entityacc{77.02}{53.9} & \entityacc{71.13}{49.8} \\
\bottomrule
\end{tabular*}
\par\smallskip
\begin{minipage}{\textwidth}
\end{minipage}
\endgroup
\vspace{-0.5cm}
\end{table*}

\subsection{Performance by Entity Type}
\tinytit{Results and Discussion} Table~\ref{tab:entity_accuracy} provides a breakdown of answer accuracy across finer-grained entity categories than those shown in Figure~1 of the main paper, comparing models with and without retrieval from the 200k knowledge base. Without retrieval, performance varies considerably across categories, with questions about people consistently among the most challenging. Even the strongest models achieve relatively low accuracy on this category, suggesting that recalling encyclopedic facts about fine-grained individual identities remains particularly difficult. In contrast, categories such as animals, plants, and sports often achieve higher accuracy, although their relative difficulty varies across models.

Introducing retrieval substantially improves performance across most categories for the stronger generators. For instance, Qwen3.5-9B improves from 20.6\% to 42.2\% on people and from 33.4\% to 64.2\% on sports and physical activities. Nevertheless, the differences between categories remain pronounced even with external knowledge, indicating that retrieval does not eliminate the challenges associated with specific entity types. Moreover, as observed in the overall results, some weaker video language models struggle to exploit retrieved information and may even perform worse than without retrieval. These findings highlight the diversity of encyclopedic knowledge required by \ours and the varying capabilities of current models across entity categories.

\section{Additional Experimental Details}

\subsection{Knowledge Base Indexing}
\label{sec:supp_kb_indexing}
\tinytit{Index Construction} 
As described in Sec.~5.1, we represent each Wikipedia document by its title and introductory summary, following prior KB-VQA approaches~\cite{caffagni2024wiki,echosight,reag}. Documents are encoded using the corresponding multimodal embedding model, and their representations are stored in a FAISS~\cite{douze2024faiss} index based on Hierarchical Navigable Small World (HNSW) graphs~\cite{malkov2018efficient}. We construct separate indices for the 200k and 2M knowledge bases and for each retriever configuration, using $\texttt{M}=32$, $\texttt{efConstruction}=200$, and Euclidean (L2) distance on L2-normalized embeddings. Index construction is performed once, offline, independently of the evaluation queries.

\tit{Retrieval Configuration} At inference time, we encode each query using the same embedding model employed to construct the corresponding index. We set the HNSW search parameter to $\texttt{efSearch}=64$ and retrieve the top-$k$ nearest documents, with $k=3$ unless otherwise specified.

\subsection{Retriever Fine-Tuning} \label{sec:supp_retriever_training} \tinytit{Training Configuration} We fine-tune Qwen3-VL-Embedding-2B and Qwen3-VL-Embedding-8B~\cite{qwenembed} on the training split of \ours. For video inputs, we target a sampling rate of 2 FPS, capped at 16 frames uniformly distributed across the full video duration. We use a visual budget of 256 tokens per frame and a maximum sequence length of 8192 tokens. We apply LoRA~\cite{hu2022lora} to the attention and MLP projections of the language backbone, keeping the original model weights, vision encoder, and visual aligner frozen. Both models are trained for one epoch with LoRA rank 8, alpha 32, dropout 0.05, BF16 precision, and gradient checkpointing. We use AdamW with an initial learning rate of $5\times10^{-5}$ for the 2B model and $1\times10^{-5}$ for the 8B model, a warmup ratio of 0.05, and a cosine learning rate schedule decaying to zero. The global batch contains 128 videos, distributed across 16 GPUs with 8 videos per GPU. 

\tit{Training Objective} We optimize a multi-positive contrastive objective based on InfoNCE~\cite{oord2018representation} to align video representations with their corresponding Wikipedia documents. Each training example consists of a video and all its associated positive documents, accommodating videos depicting multiple entities. For each global batch $\mathcal{B}$, we gather the positive documents of all videos across GPUs and deduplicate identical document inputs to form a shared candidate set $\mathcal{D}_{\mathcal{B}}$. For each video, candidate documents outside its positive set act as in-batch negatives. Given a video embedding $\mathbf{v}_i$, document embeddings $\mathbf{d}_j$, and the positive document set $\mathcal{P}(i)$, the objective is \begin{equation} 
\small
\nonumber
\mathcal{L}_i = -\frac{1}{|\mathcal{P}(i)|}\sum_{j\in\mathcal{P}(i)}\log\frac{\exp\!\left(\operatorname{sim}(\mathbf{v}_i,\mathbf{d}_j)/\tau\right)}{\sum_{k\in\mathcal{D}_{\mathcal{B}}}\exp\!\left(\operatorname{sim}(\mathbf{v}_i,\mathbf{d}_k)/\tau\right)}, \end{equation} where $\operatorname{sim}$ denotes cosine similarity and $\tau=0.1$ is the temperature. Each positive contributes equally to its video's objective, while the denominator includes both positive and negative documents in the shared candidate set. The final training loss is $\mathcal{L}=|\mathcal{B}|^{-1}\sum_{i\in\mathcal{B}}\mathcal{L}_i$.

\subsection{Answer Judge Details}
\label{app:prompts}

\tinytit{Answer Judge Prompt}
\label{app:judge_prompt}
We use Qwen3.5-4B~\cite{qwen35blog} as a semantic judge to determine whether a predicted answer is correct, given the question and the reference answer. The judge accepts equivalent formulations of the reference answer and returns a brief justification together with a binary decision, using the prompt reported below. 

\begin{promptbox}{Answer Judge Prompt}
\raggedright
\textnormal{\footnotesize\bfseries System message}\par
You are an expert evaluator for a Knowledge-Based Video Question Answering benchmark.
Your task is to compare a Model Prediction against the Ground Truth answer.\par
\smallskip
Rules:\par
1. The Ground Truth is often a short phrase, while the Model Prediction might be a full sentence.\par
2. You must evaluate if the Prediction is factually correct and aligns with the Ground Truth.\par
3. Ignore minor grammatical differences, synonyms, or extra context provided in the Prediction,
as long as the core answer matches the Ground Truth.\par
4. Output your evaluation STRICTLY in JSON format with two keys:
\char39\relax reasoning\char39\relax\ (a brief explanation)
and \char39\relax match\char39\relax\ (boolean true or false).\par
\medskip
\textnormal{\footnotesize\bfseries User message}\par
Question: \{question\}\par
Ground Truth: \{ground\_truth\}\par
Model Prediction: \{prediction\}\par
\smallskip
Output JSON:
\end{promptbox}

\tit{Answer-Judge Validation}\label{app:judge_validation}
We assess the reliability of the answer judge against human correctness annotations for 1,488 answers generated by Qwen3.5-9B using middle-frame retrieval from the 200k knowledge base. Two human annotators independently evaluate each prediction, assigning a binary label (\emph{correct} or \emph{incorrect}) based on whether the generated answer correctly addresses the question. Annotators do not have access to the judge's predictions, ensuring that their assessments are not influenced by automatic evaluations. Inter-annotator agreement reaches 98.0\%. In cases of disagreement, we adopt the more conservative label, considering an answer correct only when both annotators agree. Comparing these consolidated annotations with the answer judge's decisions yields 96.2\% agreement and a Cohen's $\kappa$ of 0.92, indicating strong consistency between automatic and human judgments.

\subsection{Retrieval-Augmented Answer Generation}
\label{app:retrieval_prompt}
For all generators, we provide the prompt below as a single user message together with the video, formatted with each model's chat template. The \texttt{\{retrieved\_context\}} field contains the top three retrieved Wikipedia documents, concatenated in retrieval order and separated by blank lines. 

\begin{promptbox}{Retrieval-Augmented Answer Generation Prompt}
\raggedright
\textnormal{\footnotesize\bfseries User message}\par
Given the context retrieved, answer the question based on the video above.\par
Question: \{question\}\par
\smallskip
\smallskip
Context:\par
\smallskip
\{retrieved\_context\}\par
\smallskip
\smallskip
If the context does not help with the question, try to shortly answer it anyway.\par
Give a short answer:\par
\end{promptbox}

\subsection{Retrieval Strategies}
\label{sec:supp_retrieval_strategies}
We provide additional implementation details for the retrieval strategies compared in Table~5 of the main paper. All strategies use Qwen3-VL-Embedding-8B~\cite{qwenembed} to construct the retrieval query, differing only in how textual and visual information is selected and encoded.

\tit{Question-Only Retrieval} The question text is directly encoded by the embedding model, without using any video frames.

\tit{Uniform Frames} We uniformly sample 16 frames across the video and encode them jointly, in temporal order, as a single video input. The resulting embedding represents the visual content without incorporating the question.

\tit{Question + Uniform Frames} We jointly encode the question text and 16 uniformly sampled video frames, producing a single multimodal embedding for retrieval.

\tit{Middle Frame} We extract the frame at the temporal midpoint of the video and encode it as a single image, without including the question.

\tit{Question-Relevant Frame} We sample one frame every 0.5 seconds and compute its cosine similarity with the question using SigLIP~\cite{siglip}. The highest-scoring frame is then encoded as a single image by the retrieval model. The question is used exclusively for frame selection and is not included in the final retrieval query.

\tit{Adaptive Keyframe Selection} We adopt AKS~\cite{aks}, which selects informative frames while preserving temporal coverage. Candidate frames are sampled at approximately 1 FPS and scored against the question using BLIP-Large COCO ITM~\cite{li2022blip}. AKS adaptively allocates a budget of up to 16 frames across temporal intervals according to their relevance scores. The selected frames are then encoded jointly by Qwen3-VL-Embedding-8B in temporal order. As with SigLIP selection, the question guides frame selection but is not provided to the embedding model, and no ground-truth entity information is used.

\tit{Document Retrieval} For all strategies, the resulting query embedding is compared against the indexed Wikipedia documents, each represented by its title and introductory summary, as described in Sec.~5.1 of the main paper. We evaluate retrieval over both the 200k and 2M knowledge bases and provide the top three retrieved documents to the answer generator. When using the fine-tuned retriever, the same query construction strategies are applied with the LoRA-adapted embedding model and its corresponding document index.

\section{Additional Qualitative Examples}

\subsection{Dataset Examples}
\begin{figure*}[t]
\vspace{-0.1cm}
    \centering
    \includegraphics[width=0.98\linewidth]{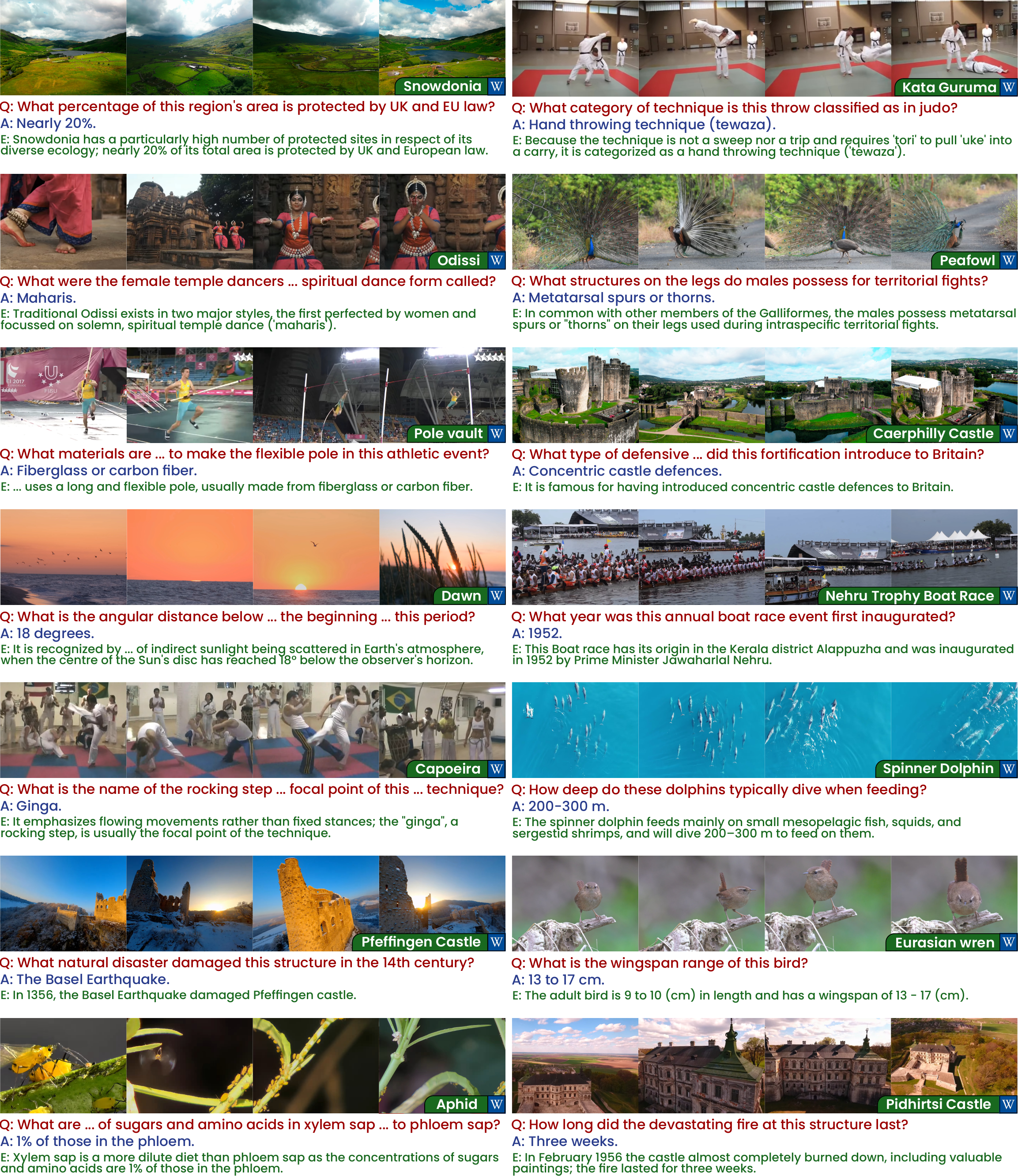}
    \caption{Qualitative examples from \ours. Each example shows video frames, the associated Wikipedia entity, a question (Q), its answer (A), and supporting evidence (E) from the corresponding Wikipedia article. Spanning natural phenomena, wildlife, sports, cultural practices, and landmarks, these examples illustrate how answering the questions connects visual recognition with encyclopedic knowledge beyond what is directly observable in the video.}
    \label{fig:supp_ds_qual}
    \vspace{+2.4cm}
\end{figure*}

In Fig.~\ref{fig:supp_ds_qual}, we show examples from \ours spanning wildlife, landmarks, sports, and cultural practices. For each example, we present four frames from the video alongside the associated entity, the question, the reference answer, and the passage from Wikipedia that supports it. The questions refer to what is shown in the clip and ask about facts specific to it. For example, the footage of the Nehru Trophy Boat Race shows the event, while the accompanying passage gives the year it was first held. In the capoeira example, the question refers to the rocking step performed in the video, and the passage gives its name, \emph{ginga}.

\subsection{Retrieval-Augmented Answer Generation}
Fig.~\ref{fig:supp_ds_qual2} presents ten examples in which retrieval corrects the zero-shot answer of Qwen3.5-9B. We keep the video and question fixed and add the top-3 Wikipedia articles retrieved from the 200k knowledge base. In every example, the reference article is retrieved and the augmented answer agrees with the reference. The excerpts provide entity-specific facts that are not directly observable in the frames. For instance, Steamboat Geyser can vent steam for up to 48 hours after an eruption, while the symbolic bathing ceremony at the Temple of the Tooth takes place on Wednesdays.

\subsection{Generation Outcomes and Failure Cases}
Retrieval effect depends on both the documents it returns and how the generator uses them. We therefore compare the correctness of the answers with and without retrieval and check whether the reference article appears among the top-3 retrieved documents. We call its presence a retrieval hit and its absence a miss. Examining these outcomes together lets us distinguish corrections, persistent errors, and regressions while accounting for the evidence available to the generator. A hit can still lead to a wrong answer, whereas a miss may return useful facts about a related entity.

Table~\ref{tab:retrieval_generation_cases} reports the eight cases for the 10,876 paired test questions evaluated with Qwen3.5-9B and the 200k knowledge base. Counts and percentages use the same answer judgments as the reported accuracies.

\begin{table}[t]
\centering
\small
\setlength{\tabcolsep}{3.0pt}
\renewcommand{\arraystretch}{1.12}
\caption{Retrieval and answer-generation outcomes for Qwen3.5-9B on \ours with the 200k knowledge base. A tick denotes a correct answer or a retrieval hit; a cross denotes an incorrect answer or a miss. Retrieval hits require the reference article in the top three. Counts and percentages cover all test set questions, using the same answer judgments as the reported accuracies. Percentages may not sum to exactly 100 due to rounding. Case A is illustrated in Fig.~\ref{fig:supp_ds_qual2}; cases B--H appear in Fig.~\ref{fig:supp_ds_fail}.}
\label{tab:retrieval_generation_cases}
\vspace{-0.2cm}
\begin{tabular}{ccccrr}
\toprule
Case & \shortstack{w/o Retrieval} & \shortstack{w/ Retrieval} & \shortstack{Retrieval Hit} & Count & \% \\
\midrule
A & \xmark & \cmark & \cmark & 3,061 & 28.1 \\
B & \xmark & \cmark & \xmark & 402 & 3.7 \\
C & \xmark & \xmark & \cmark & 177 & 1.6 \\
D & \xmark & \xmark & \xmark & 4,258 & 39.2 \\
E & \cmark & \cmark & \cmark & 1,367 & 12.6 \\
F & \cmark & \cmark & \xmark & 918 & 8.4 \\
G & \cmark & \xmark & \cmark & 42 & 0.4 \\
H & \cmark & \xmark & \xmark & 651 & 6.0 \\
\midrule
\multicolumn{4}{l}{Total} & 10,876 & 100.0 \\
\bottomrule
\end{tabular}
\vspace{-0.3cm}
\end{table}

\begin{figure*}[t]
\vspace{-0.1cm}
    \centering
    \includegraphics[width=0.98\linewidth]{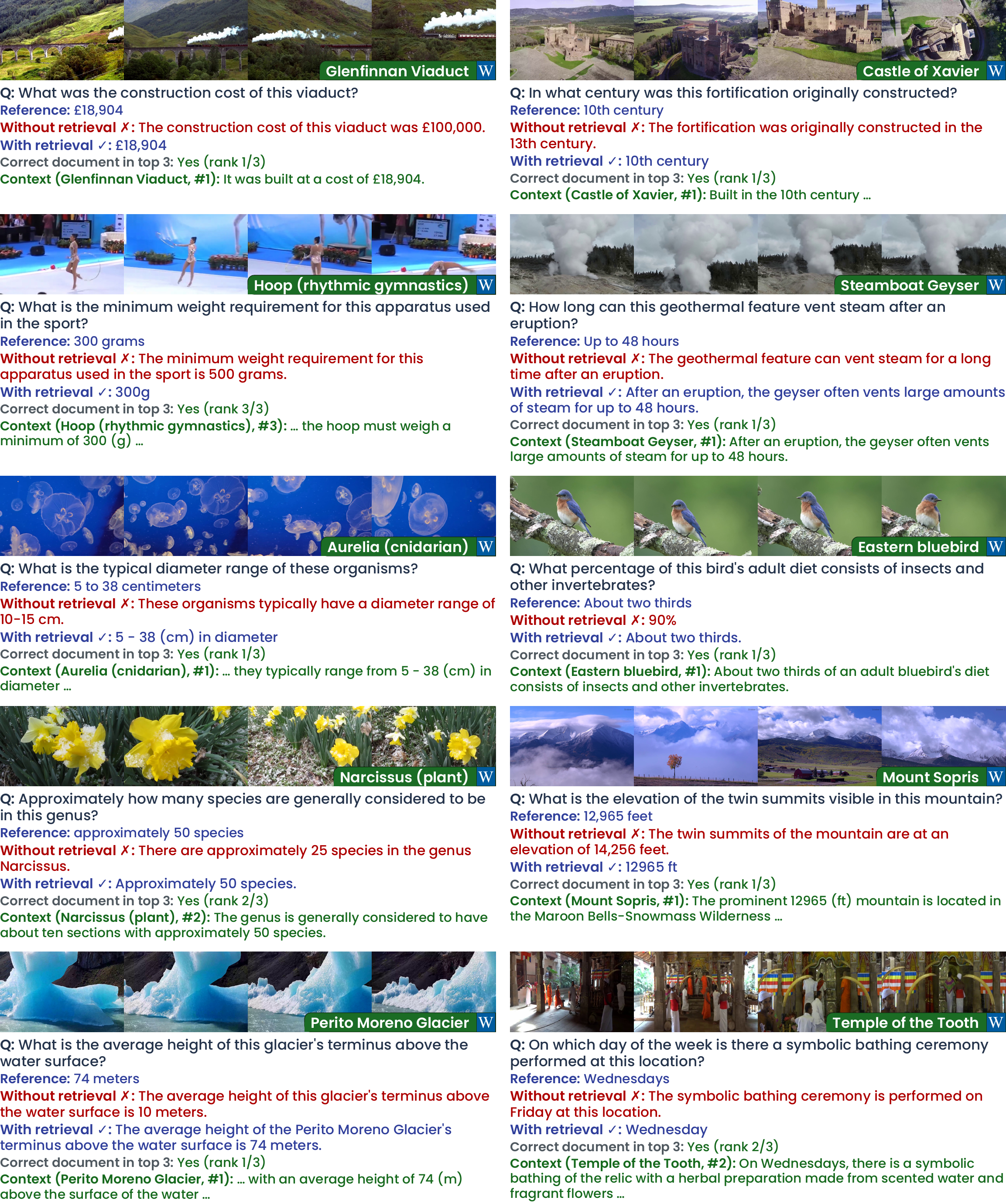}
    \caption{Successful retrieval-augmented answer generation on \ours with Qwen3.5-9B. Each example shows four video frames, the target entity, a question and reference answer, and model outputs without and with the top three Wikipedia articles retrieved from the 200k knowledge base. All ten examples illustrate case A in Table~\ref{tab:retrieval_generation_cases}: retrieval includes the reference article and corrects the initial answer. Context excerpts identify their source article and retrieval rank. Blue and red outputs indicate correct and incorrect answers, respectively.}
    \label{fig:supp_ds_qual2}
    \vspace{-0.4cm}
\end{figure*}

\tit{A: Correction with a retrieval hit (28.1\%)}
The answer changes from incorrect to correct when the reference article is retrieved. This occurs in 3,061 questions and is illustrated by all ten examples in Fig.~\ref{fig:supp_ds_qual2}. The retrieved passages supply the entity-specific facts missing from the zero-shot answers, connecting the entity recognized in the video to the encyclopedic information needed for the question.

\tit{B: Correction with a retrieval miss (3.7\%)}
The answer becomes correct in 402 questions despite the absence of the reference article. A related document may still provide the information needed to answer. For Garzweiler surface mine, the zero-shot output repeats the mine's name instead of naming its operator. The retrieved Bagger 293 article (rank 2) describes an excavator at the Hambach mine and identifies its owner as RWE Power AG. The augmented answer gives this company, matching Garzweiler's operator. The retrieval misses the target entity, but the context contains a relevant fact shared with another entity; reference-article recall alone does not capture this contribution.

\tit{C: Persistent error with a retrieval hit (1.6\%)}
Both answers are incorrect in 177 questions despite retrieval of the reference article. The generator must still associate the right fact with the entity in the video when several articles are supplied together. For whitemargin unicornfish, the reference passage states 100\,cm, but the model answers 45\,cm, matching the retrieved \emph{Naso lituratus} article. For Tay Bridge, it gives the 48,115 rivets stated for a girder of Runcorn Railway Bridge instead of the reference's three million. These outputs are consistent with selecting information about a different entity even when the required evidence is available.

\tit{D: Persistent error with a retrieval miss (39.2\%)}
This is the largest group, with 4,258 questions: the zero-shot answer is incorrect, retrieval misses the reference article, and the augmented answer remains incorrect. \emph{Morris dance} and \emph{Chrysaora hysoscella} illustrate this combination. Improving reference-article coverage could help these questions, although the errors in case C show that correction would still depend on the generator selecting and using the appropriate evidence.

\tit{E: Correct answer retained with a retrieval hit (12.6\%)}
Both answers are correct and the reference article is retrieved in 1,367 questions. For Takoyaki, the model names ``tenkasu'' without retrieval, and the added article explicitly identifies the tempura scraps by the same name. The context agrees with an answer the model already provides correctly. These questions contribute to final accuracy, but they do not represent an accuracy gain from retrieval.

\tit{F: Correct answer retained with a retrieval miss (8.4\%)}
The 918 questions in this group retain a correct answer despite a retrieval miss. They account for 58.5\% of initially correct answers whose reference article is missed, making this an important part of the model's behavior: adding context often preserves a valid answer even when retrieval fails to find the target page. Fortress of Tustan provides a clear example of resistance to unrelated context. The answer remains ``Salt'' although the retrieved passages describe German rock formations. This group measures answer stability when the reference article is missed. It does not imply that the retrieved passages are irrelevant or that the model ignores them, since related articles can still help, as in B.

\tit{G: Regression with a retrieval hit (0.4\%)}
Only 42 questions change from a correct to an incorrect answer despite retrieval of the reference article. It is desirable that this frequency is low: the model already gives a correct answer, and supporting evidence is available, yet the added context leads to an error. Such regressions cannot be explained by absence of the reference article. For the northern elephant seal, the model changes 11 months to 15--16 months, matching the gestation period in the retrieved walrus passage. This agreement is consistent with distractor interference, although the outputs alone do not establish the internal cause. Among initially correct answers with a retrieval hit, the regression rate is 3.0\%.

\tit{H: Regression with a retrieval miss (6.0\%)}
A correct zero-shot answer becomes incorrect in 651 questions where the reference article is absent. These reversals are more frequent than those with a hit in case G and show the risk of adding misleading context to a question the model already answers correctly. Lal Bagh and Edmund Pettus Bridge illustrate this loss of correct answers, in contrast to the answer stability observed under retrieval misses in case F.

Overall, retrieval corrects 3,463 answers (31.8\%) and degrades 693 (6.4\%), increasing accuracy on this paired cohort from 27.4\% to 52.9\%.

\begin{figure*}[t]
\vspace{-0.1cm}
    \centering
    \includegraphics[width=0.98\linewidth]{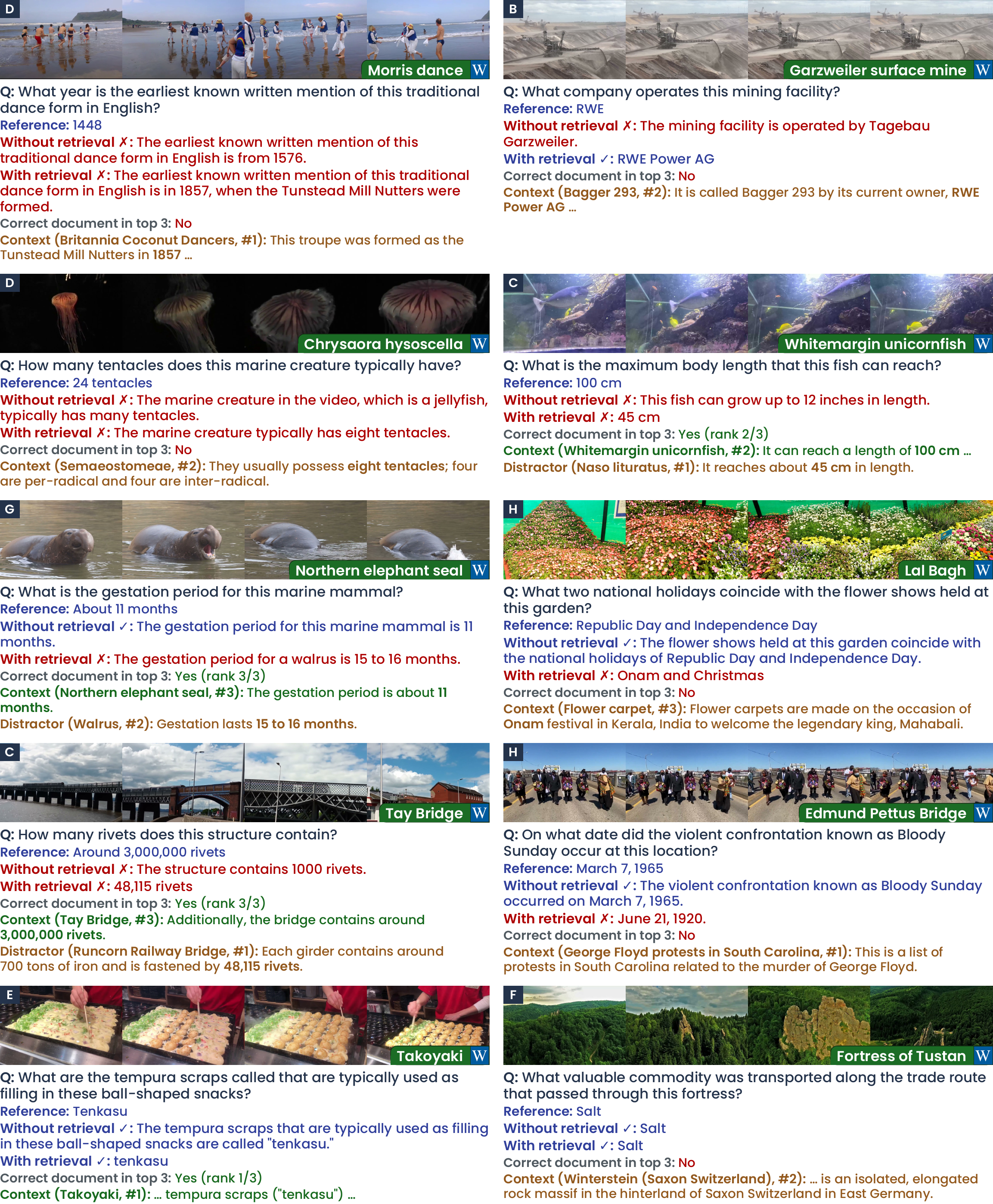}
    \caption{Retrieval and generation outcomes on \ours with Qwen3.5-9B and the 200k knowledge base. Ten examples cover cases B--H of Table~\ref{tab:retrieval_generation_cases}; case A appears in Fig.~\ref{fig:supp_ds_qual2}. Letters identify the case of each example. Each panel shows four frames, the entity, question, reference answer, paired model outputs, reference-article presence in the top three, and retrieved excerpts with source and rank. Blue/red outputs denote correct/incorrect answers.}
    \label{fig:supp_ds_fail}
    \vspace{-0.4cm}
\end{figure*}

\tit{Qualitative Examples}
Fig.~\ref{fig:supp_ds_fail} contains ten examples covering cases B--H, complementing case A in Fig.~\ref{fig:supp_ds_qual2}. Panel letters correspond to Table~\ref{tab:retrieval_generation_cases}. The reference-article indicator records retrieval success separately from answer correctness, and the excerpts identify the source and rank of the passages given to the model. Where relevant, an additional distractor excerpt shows the competing fact reflected in an incorrect answer. The final row contrasts Takoyaki (E), with the reference article present, and Fortress of Tustan (F), with it absent. The selection includes rare edge cases such as G that occur in the evaluated outputs; their frequencies are reported in the table.

\section{Limitations}
\ours is built from videos hosted on Wikimedia Commons and linked to Wikidata entities, which naturally favors well-documented entities with publicly available visual content and may limit the coverage of less represented domains. While our construction pipeline combines a human-calibrated multimodal judge with extensive quality assessments, some incorrect video--entity associations or ambiguous questions may still remain. Our additional human audit nevertheless confirms 95.9\% of the inspected associations under a strict agreement criterion. Furthermore, the two knowledge bases are designed to contain the reference Wikipedia pages of all target entities, enabling controlled and reproducible retrieval evaluation, although real-world applications may also involve knowledge that is unavailable in the retrieval corpus. The dataset currently includes only English questions, answers, and supporting documents, leaving multilingual evaluation as a possible extension. Finally, while videos introduce challenges related to identifying entities across multiple frames and changing viewpoints, not every question requires temporal understanding. Some entities can be identified from a single informative frame, whereas others, such as athletic techniques or performed actions, benefit from observing motion over time. Nevertheless, \ours provides a large-scale and carefully validated dataset for studying how video language models connect visual evidence with external encyclopedic knowledge, establishing a foundation for future research in knowledge-based VideoQA.

\end{document}